\documentclass[10pt,twocolumn,letterpaper]{article}
\usepackage[cvprfinal]{cvpr}      
\usepackage{iftex}
\ifXeTeX   
  \usepackage{fontspec}
\fi

\usepackage{cuted} 

\usepackage{currfile} 

\usepackage{caption} 

\usepackage{xspace}
\newcommand{\paper}{\emph{HTP}\xspace}

\makeatletter
\DeclareRobustCommand\onedot{\futurelet\@let@token\@onedot}
\def\@onedot{\ifx\@let@token.\else.\null\fi\xspace}

\def\eg{\emph{e.g}\onedot} 
\def\ie{\emph{i.e}\onedot} 
 
 \def\vs{\emph{vs}\onedot}

\makeatother

\AtEndPreamble{
    \crefname{figure}{Fig.}{Figs.}
    \Crefname{figure}{Figure}{Figures}
    \crefname{equation}{Eq.}{Eqs.}
    \Crefname{equation}{Equation}{Equations}
    \creflabelformat{equation}{#2#1#3}
    \crefname{table}{Tab}{Tabs}
    \Crefname{table}{Table}{Tables}
}

\usepackage{graphicx,amsmath,amssymb,booktabs,xcolor,threeparttable,adjustbox,colortbl}
\usepackage{multirow}
\newcommand{\std}[1]{}
\usepackage{arydshln} 
\definecolor{tabfirst}{HTML}{FFE3E3} 
\definecolor{tabsecond}{HTML}{FFF0DC} 

\definecolor{eqDataFg}{HTML}{1A5276}
\definecolor{eqEikFg}{HTML}{117864}
\definecolor{eqTubeFg}{HTML}{6C3483}
\definecolor{eqSheetFg}{HTML}{A93226}
\definecolor{eqModFg}{HTML}{1E8449}
\definecolor{eqVsFg}{HTML}{B9770E}

\newcommand{\mdata}[1]{\textcolor{eqDataFg}{#1}}
\newcommand{\tdata}[1]{\textcolor{eqDataFg}{\textbf{#1}}}
\newcommand{\meik}[1]{\textcolor{eqEikFg}{#1}}
\newcommand{\teik}[1]{\textcolor{eqEikFg}{\textbf{#1}}}
\newcommand{\mtube}[1]{\textcolor{eqTubeFg}{#1}}
\newcommand{\ttube}[1]{\textcolor{eqTubeFg}{\textbf{#1}}}
\newcommand{\msheet}[1]{\textcolor{eqSheetFg}{#1}}

\newcommand{\mmod}[1]{\textcolor{eqModFg}{#1}}

\newcommand{\mvs}[1]{\textcolor{eqVsFg}{#1}}

\definecolor{cvprblue}{rgb}{0.21,0.49,0.74}
\usepackage[pagebackref,breaklinks,colorlinks,allcolors=cvprblue]{hyperref}

\def\confName{CVPR}
\def\confYear{2027}

\title{\paper: Hessian Tube Priors on Neural SDFs for Sparse Vessel Reconstruction}
\iftoggle{cvprfinal}{%
    \usepackage{microtype}
    \author{
      Ashish Sinha$^{1,2}$ \quad
      Ghassan Hamarneh$^{3}$\\
      $^{1}$UC Berkeley \quad
      $^{2}$UC San Francisco \quad
      $^{3}$Simon Fraser University\\
      {\tt\small ashish\_sinha@berkeley.edu} \quad
      {\tt\small hamarneh@sfu.ca}
  }
}{%
    
  \author{Anonymous}
}

\begin{document}
\maketitle
\begin{strip}
\centering
\includegraphics[width=\linewidth]{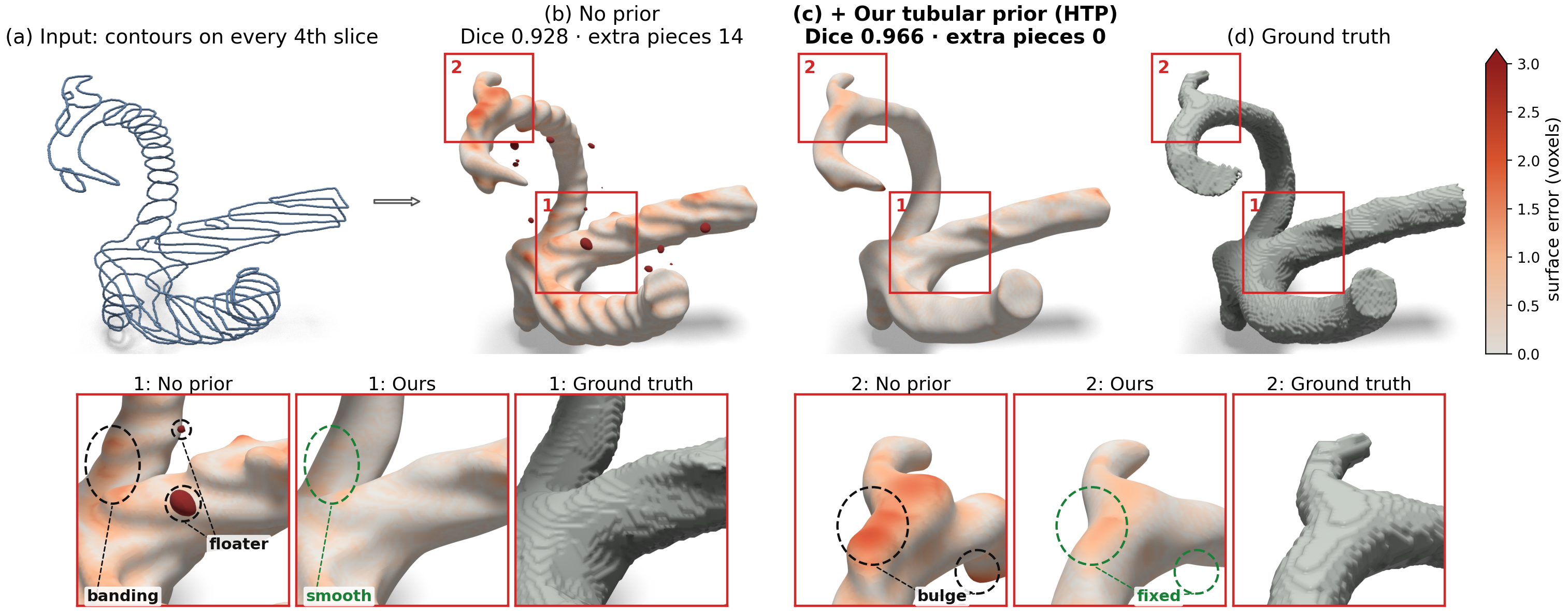}
\captionsetup{hypcap=false}
\captionof{figure}{\textbf{Sparse vessel reconstruction ($k=4$) on IntrA~\cite{yang2020intra}.}
Fitting a neural SDF without a prior (b) on sparse input (a) produces inter-slice banding, bulging and disconnected floaters (bottom: 1).
Our Hessian tube prior (c) recovers a smooth, connected vascular surface (bottom: 2).
The surface is colored by distance error to ground truth (d). 
For illustration, we only show vessel contours at every $k$-th slice.
}
\captionsetup{hypcap=true}
\label{fig:teaser}
\end{strip}

\begin{abstract}
Accurately reconstructing a vessel from sparse annotations is an ill-posed problem and often fails to model thin, highly-branched anatomies due to discrete resolutions, and results in disconnected vessel segments, and merging of nearby vessels.
Neural signed distance functions (SDFs) offers to represent vascular geometry as continuous surface independent of the grid resolution, and uses various first- and second-order regularizing terms such as eikonal, curvatures, and Hessians to enforce smoothness, connectivity, and tubularity on the learned SDF.
However, they do not resolve inter-slice ambiguity for vessels: mean curvature shrinks thin tubes, singular-Hessian penalties vanish on exact SDFs, and zero Gaussian curvature leads to planar sheets.
To address these challenges, we introduce
\paper, a scale-invariant Hessian prior that biases neural SDFs toward tubular geometry without penalizing small-vessels.
Specifically, we formulate tubular energy as a ratio of Gaussian and squared mean curvature of the vessel surface, and spatially modulate it within unobserved regions to promote tubularity while preventing flat sheets and floaters or islands. 
We evaluate \paper for sparse reconstruction across diverse anatomies spanning cerebral vessels, airways, and brain aneurysms.
Our method consistently outperforms existing regularizers on  Dice, and clDice, while remaining within 0.5\% Dice  of dense reconstruction.
Moreover, we demonstrate the utility of our sparsely reconstructed vessels by using it to train a latent diffusion model conditioned on vessel-attributes, such as radius, and length, enabling realistic, and controllable synthesis of 3D vasculatures.
The code is available at: \href{https://github.com/sinAshish/Hessian_Vessel_Priors}{https://github.com/sinAshish/Hessian\_Vessel\_Priors}.
\end{abstract}
\section{Introduction}
\label{sec:intro}
Accurate 3D vascular models are essential for clinical decision-making, including neurovascular intervention planning for intracranial aneurysms~\cite{yang2020intra}, flow assessment in stroke~\cite{yang2023topcow}, hepatic surgical planning~\cite{soler2010ircadb,antonelli2022msd}, and patient-specific hemodynamic simulation~\cite{hong2020high,alblas2022going}.
In clinical practice, however, manually segmenting thin, branching vessels across hundreds of 3D CT and MRI Angiography (CTA and MRA) slices is labor-intensive, so 
users often annotate only a sparse subset of 2D slices~\cite{yang2023topcow}.
Automated segmentation~\cite{poon2008efficient,top2011active} models suffer from similar incompleteness, frequently fragmenting thin or low-contrast vessels~\cite{zhang2023atm}.

\begin{figure}
    \centering
    \includegraphics[width=\linewidth]{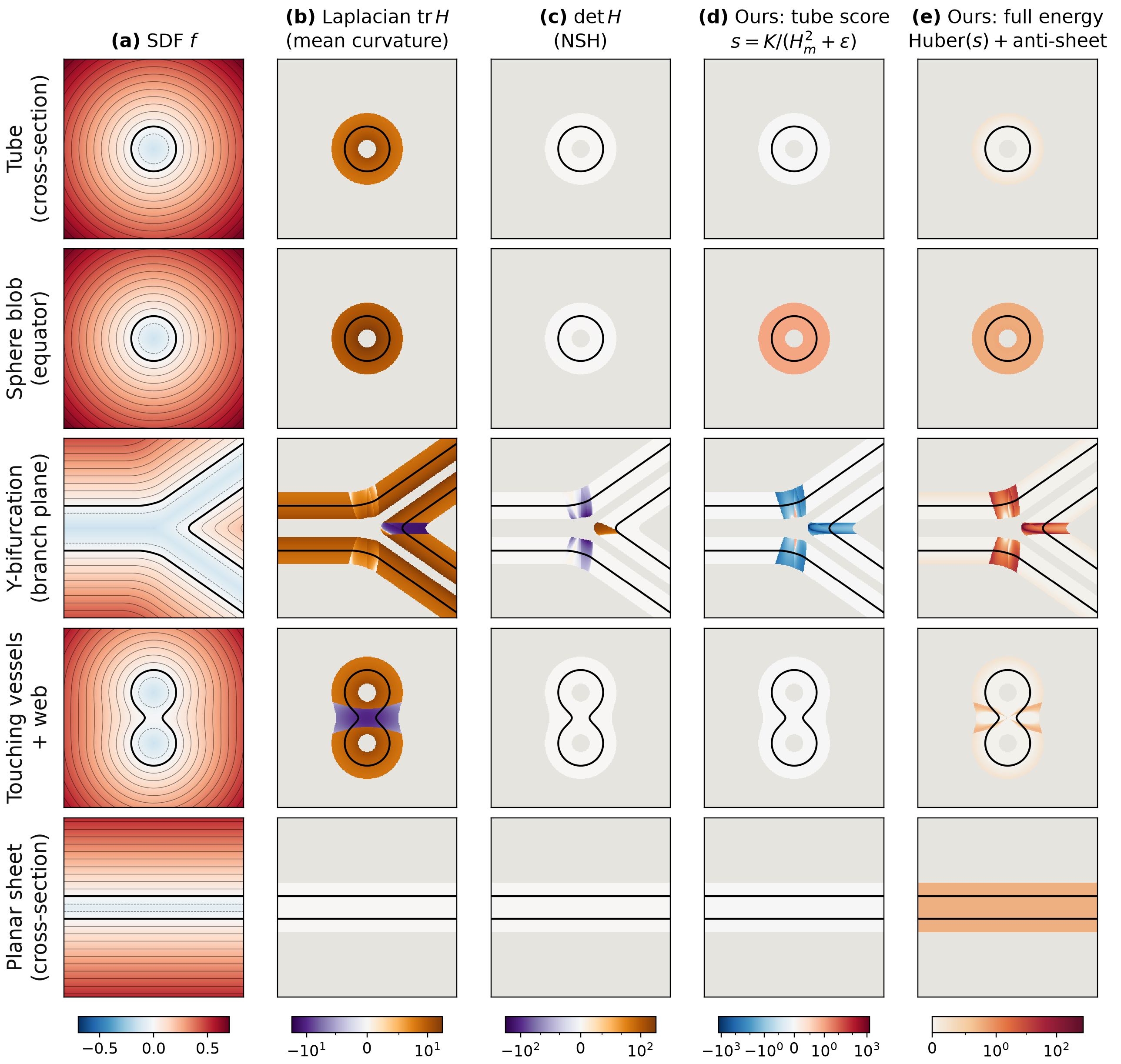}
    \caption{\textbf{Responses of second-order SDF priors} on cross-sections of tube, sphere, bifurcation, touching vessels, and sheet (top $\to$ bottom), visualized as SDF (a). 
    Mean curvature (b) penalizes the tube most, and $\det H$ (c) is zero on nearly all shapes. 
    Our tube score (d) is zero on tubes but misses webs and sheets; our full energy (e) penalizes both while leaving the tube near zero.
    }
    \label{fig:prior_prop}
\end{figure}

Recovering a continuous 3D vasculature from sparse 2D cross-sections is an ill-posed problem due to geometrical ambiguity between the annotated slices.
Despite significant progress in surface reconstruction, existing methods struggle to recover anatomically accurate vasculatures, since these methods operate on discrete grid resolutions~\cite{frangi1998,wittmann_vesselfm_2025}, and if the vessel radii is less than 1 voxel, these methods either are unable to recover the thin branches or fuse the vessels together when they are very close to each other.
Neural SDFs\footnote{We use neural SDF, neural fields, INR interchangeably.}~\cite{gropp2020igr,sitzmann2020implicit} provide a promising approach for addressing this challenge, as it learns continuous, resolution-independent surface and offers exact computation of first- and second-order spatial derivatives to regularize the geometrical properties of a vessel.
However, existing geometrical regularizers such as eikonal, constrains~\cite{lipman_phase_2021} the surface to be smooth by enforcing a unit gradient magnitude, while leaving surface curvature between slices unconstrained, and existing implicit-surface priors impose the wrong geometric assumptions for vasculature.

As shown in \cref{fig:prior_prop}, existing regularizers are not able to exploit the local geometrical properties of a vessel.
First-order off-surface regularizers such as VesselSDF~\cite{vesselsdf2025} suppress floaters but cannot distinguish a tube from parallel-running vessels, and applying any regularizer uniformly across the volume erodes the thin branches.
Second-order regularizers, namely Laplacian energy-based methods, \eg, mean-curvature regularization~\cite{li2023neuralangelo} concentrates the penalty on thin branches causing them to shrink or disappear, since the regularization is intrinsically inversely proportional to the vessel radius.
Similarly, Hessian-based penalty, such as NSH~\cite{wang2023nsh} vanish on any valid SDF because the curvature along the surface normal direction is always zero curvature, providing no distinction between a tube, a spherical floater, or a flat sheet.
Additionally, curvature-based priors developed for CAD models~\cite{dong2024neurcadrecon,yin2025flatcad} enforce zero Gaussian curvature, and responds to cylindrical tubes but fails to distinguish them from flat sheets and touching vessels.

To address these limitations, we propose a radius-invariant, spatially modulated Hessian-based tube prior for neural SDFs.
Our method relies on the key geometric intuition that a tubular vessel bends around its circular cross-section while remaining locally straight along its centerline, whereas a spherical blob curves in all directions.
Since any surface can have only two principal curvatures $\kappa_1$ and $\kappa_2$, and Gaussian curvature multiplies the two principal surface curvatures, it vanishes on a cylinder of any radius while remaining positive on a sphere.
However, Gaussian curvature alone scales inversely with squared radius and disproportionately penalizes shape distortions on thin vessels more compared to large trunks.
Similar to Gaussian curvature, mean curvature also scales inversely with radius.
Therefore, by normalizing Gaussian curvature by squared mean curvature, the energy term becomes invariant to radius.
The resulting scale-invariant ratio is zero on tubes of any radius, one on spherical blobs of any size, and negative at saddle-like bifurcations (\cref{fig:prior_prop}).
Despite enforcing vesselness using surface curvatures, there might still be some floaters and planar regions, due to the ill-posed nature of reconstruction in-between slices.
To eliminate the remaining planar degeneracy where both curvatures vanish on flat sheets and touching vessels, we combine our tubular prior with an anti-sheet regularizer that penalizes surfaces flatter than the widest vessel observed in the slices.
Despite these regularizations, 
a global prior would compete with ground truth (GT) contours on the annotated slices, so we spatially modulate regularization by its proximity to observed slices so that it 
gradually penalizes ambiguities in the unobserved regions only, thereby suppressing any floaters.

Additionally, we evaluate the efficacy of sparsely-reconstructed vessels to 
perform annotation-efficient generative modeling 
conditioned on vessel attributes, such as radius, and centerline length.
Existing generative methods~\cite{feldman2023vesselvae,vesselgpt2025,sinha2024trind,vesseltok2026} require complete 3D segmentations for learning the data distribution, and either memorize tree datasets, fails to learn properties of a vessel, or produces fragmented thin branches.
We show that SDFs learnt from sparse-slice annotations can learn a meaningful data distribution via our proposed radius-aware centerline-to-SDF autoencoder~\cite{kingma2013auto} and attribute-conditioned latent diffusion model (LDM), enabling realistic, controllable 3D vascular synthesis without dense manual annotations.

In summary, our contributions are:
\begin{enumerate}
\item We propose~\paper, a scale- and orientation-invariant Hessian-based tube prior for neural SDFs that separates tubular vessels from spherical blobs and planar sheets without penalizing thin branches (\cref{sec:tube,fig:prior_prop});
\item We 
introduce an observation-aware spatial modulation that confines 
regularization 
only to
unobserved regions, 
limiting branch erosion on annotated slices and suppresses floaters (\cref{sec:tube});
\item Additionally, we show
downstream use of our regularized-SDFs, and propose a radius-aware centerline-to-SDF autoencoder, and attribute-conditioned LDM 
to allow
controllable 3D vascular synthesis 
(\cref{sec:gen}), and;
\item Lastly, we conduct a comprehensive evaluation of first- and second-order 
regularizers across five synthetic and seven clinical datasets, demonstrating $11\text{--}36\%$ reduction in required 
annotations and a $71\%$ to $8\%$ reduction in false vessel merges (\cref{sec:experiments,sec:results}).
\end{enumerate}

\section{Related work}
\label{sec:related}

\paragraph{Vessel reconstruction.}
Vascular reconstruction has traditionally relied on discrete representation such as voxel grids~\cite{luboz2005vascular,martin2017vascular}, meshes~\cite{yang2020intra}, minimal paths~\cite{lorigo2001curves,li2007vessels,poon2007live}, or parametric sweep surfaces
~\cite{kretschmer2013interactive,hong2020high}.
Voxel and mesh-based methods depend on grid resolution, while sweep-based models require a precomputed centerline graph, 
which is unreliable when only sparse slices are observed.
Image-based vesselness filters
~\cite{frangi1998} distinguish tubes from blobs and plates through Hessian eigenvalue ratios.
However, their responses depend on the selected Gaussian scale and voxel resolution, and they regularize image intensities rather than a reconstructed surface.
Recent methods therefore use neural implicit fields to represent vascular geometry continuously, including reconstruction from 2D projections~\cite{neca2024}, centerline graphs from 3D CT~\cite{vesselfusion2026}, and distance field regularization to reduce floaters~\cite{vesselsdf2025}.
Although these methods are resolution independent and produce a smooth surface, they fail to resolve geometric ambiguity in unobserved regions.
This ambiguity motivates the geometric regularization of neural implicit surfaces to produce a continuous, smooth and tubular vessel.


\paragraph{Neural SDF Regularizers.}
Existing approaches exploit the properties of a valid SDF to regularize the geometry and topology learnt by a neural SDF using topology aware objectives, or first and second order priors.
Eikonal term~\cite{gropp2020igr} penalizes SDF gradient to have unit norm, but does not constrain the shape of its zero level set.
Under sparse supervision, different surfaces can therefore satisfy the eikonal constraint while exhibiting different curvature between the observed slices.
VesselSDF~\cite{vesselsdf2025} adds a far-field floater penalty and first-order gradient smoothing, while topology-aware losses preserve centerlines or persistent homology features~\cite{shit2021cldice,hu2019topoloss,clough2020topoloss,sdfconnect2025,stitch2025}
Several methods~\cite{ben2022digs, calakli2011ssd, zhang2022critical} introduce higher-order regularization to address the geometric ambiguity in unobserved regions.
Mean-curvature 
~\cite{li2023neuralangelo} penalizes a cylinder surface inversely to its radius (\cref{fig:prior_prop}a)
and therefore acts strongly on thin vessels and
shrinks small branches.
Neural-Singular-Hessian (NSH)~\cite{wang2023nsh} 
does not constrain the two tangential principal curvatures because an exact SDF has a zero Hessian eigenvalue in the surface-normal direction.
In other words, it is unable to distinguish a tubular geometry from a spherical blob or a planer sheet.
Similarly, curvature-based methods~\cite{dong2024neurcadrecon, yin2025flatcad}
encourage zero Gaussian curvature, 
a property shared by tubes and flat surfaces alike.
In contrast, we formulate a scale-invariant curvature ratio 
on the SDF, paired with an anti-sheet term
to distinguish tubes from non-tubular geometry.

\paragraph{Generative modeling of vasculatures.}
The continuous surfaces recovered from sparse observations can be utilized for data generation.
Early vascular synthesis used physiological branching laws~\cite{murray1926}, L-systems~\cite{zamir2001arterial}, and constrained constructive optimization~\cite{hamarneh2010vascusynth,talou2021adaptive}.
While fully connected, these rule-based methods cannot model patient-specific variation or diverse pathologies.
Data-driven generators represent vessels as recursive
graphs~\cite{feldman2023vesselvae,vesselgpt2025},
voxel or projection-conditioned diffusion models~\cite{vesseldiffusion2025}, weight-space INR diffusion~\cite{sinha2024trind}, or latent token sets~\cite{vesseltok2026}.
Prior methods either 
guarantee tree connectivity but require ad-hoc processing to recover surface geometry, 
or lack control over vessel generation, such as thickness, length, junctions, and aneurysm presence.
We overcome these limitations with a radius-aware centerline-to-SDF autoencoder and an attribute-conditioned diffusion model~\cite{karras2022edm} 
to generate realistic and controllable vessels (~\cref{fig:gen-control}).
\section{Method}
\label{sec:method}
\begin{figure*}[t]
\centering
\includegraphics[width=0.95\linewidth]{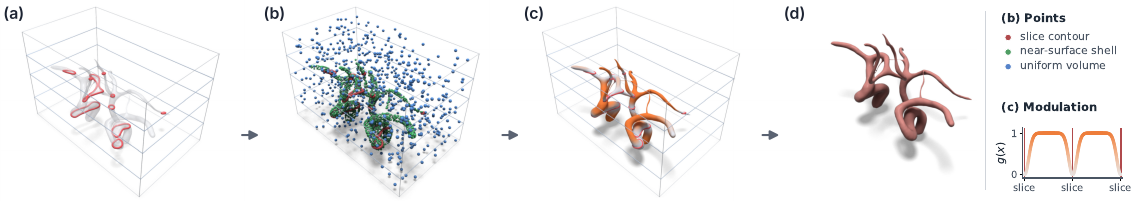}
\caption{\textbf{Method overview.}
(a) Sparse slice annotations $\Omega_\text{obs}$ on TopCoW~\cite{yang2023topcow}.
(b) Sampled points: slice contours (red), near-surface points $X_\text{shell}$ on $f=0$ (green), and uniform volume points (blue).
(c) The Hessian tube prior is evaluated on $X_\text{shell}$ and modulated by distance $d$ to the nearest observed slice via $g(x)=1-\exp(-(d/\sigma_g)^2)$.
(d) Reconstructed zero-level-set vessel surface.}
\label{fig:method}
\end{figure*}

Given a 3D volume with sparsely annotated 2D slices (\cref{fig:method}a), we reconstruct a continuous 3D vascular surface by fitting a neural SDF $f(x;\theta)$ (\cref{sec:prelim}).
To resolve the geometric ambiguity in-between slices without shrinking thin branches or merging adjacent vessels, we propose a radius-invariant Hessian prior (\cref{sec:tube})
that favors tubular geometry, and a spatial modulator that limits the prior near observed geometry.
\Cref{fig:method} illustrates the reconstruction pipeline.

\begin{figure}[ht]
\centering
\includegraphics[width=0.75\linewidth]{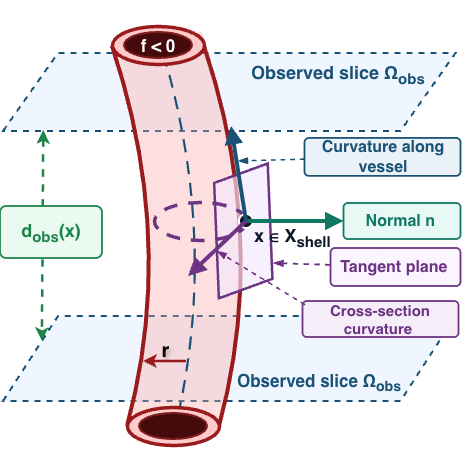}
\caption{\textbf{Loss Schematic Overview}: At a surface point $x$ with normal $n$, the tangent plane contains two directions: around the cross-section (curved) and along the vessel (nearly straight).
$d_\text{obs}(x)$ is the distance from $x$ to the nearest slice.
}
\label{fig:loss}
\vspace{-1em}
\end{figure}

\subsection{Neural SDFs}
\label{sec:prelim}
\label{sec:problem}
\label{sec:fit}
Let $V\subset\Omega=[-1,1]^3$ denote the 3D vessel volume and $y=\mathbf{1}_V$ its binary segmentation with voxel spacing $h$.
We observe $y$ on every $k$-th axial slice:

\begin{equation}
\mdata{\Omega_\text{obs}}
=\textstyle\bigcup_j\big\{x\in\Omega:\underbrace{x_3=z_0+jkh}_{\text{every $k$-th axial slice}}\big\},
\label{eq:obs-domain}
\end{equation}
where $k>1$ for sparse supervision and $\Omega_\text{obs}=\Omega$ under dense supervision $k=1$.
We seek zero sublevel set of vessel volume $\hat V=\{x\in\Omega:f(x;\theta)\leq 0\}$ realized as an MLP
$f(x;\theta):\Omega\to\mathbb R$ whose boundary $\partial\hat V=\{x\in\Omega:f(x;\theta)=0\}$ is a zero level set.

Optimizing SDF's parameters $\theta$ requires a combination of data supervision and geometric constraints~\cite{lipman_phase_2021}:
\begin{equation}
\min_\theta\;
\mdata{\underbrace{\mathcal L_\text{data}(f;y,\Omega_\text{obs})}_{\text{slice fidelity}}}
+\lambda_\text{eik}\meik{\underbrace{\mathcal L_\text{eik}(f)}_{\substack{\text{unit gradient}\\\lVert\nabla f\rVert=1}}}
\label{eq:variational-objective}
\end{equation}
where $\lambda_{eik}$ is a weighing hyperparameter.
$\teik{$\mathcal L_\text{eik}$}=\mathbb E_{x\in\Omega}(\lVert\nabla f(x)\rVert-1)^2$ ensures a smooth surface by enforcing unit gradient norm on $f$~\cite{gropp2020igr}. 

Under sparse supervision, however,~\cref{eq:variational-objective} cannot approximate a valid SDF in unobserved regions between slices.
We therefore supervise occupancy only on the observed slices and use the observed contours to approximate the zero-level set.
Inspired by~\cite{wang2023nsh}, we relax the occupancy term in
$\tdata{$\mathcal L_\text{data}$}=\tdata{$\mathcal L_\text{occ}$}+\tdata{$\mathcal L_\text{surf}$}$, to offer more expressiveness near slices: 
\begin{equation}
\mdata{\mathcal L_\text{occ}}
=\mathbb E_{x\in\mdata{\Omega_\text{obs}}}\operatorname{BCE}\!\Big(\underbrace{\sigma(-f(x)/\tau)}_{\text{soft occupancy}},\,y(x)\Big),
\label{eq:occupancy-loss}
\end{equation}
where $\tau=0.25$ by default, and 
\begin{equation}
\begin{aligned}
\mdata{\mathcal L_\text{surf}}
=\mathbb E_{p\in\partial y}\!\Big[
&\mdata{\underbrace{|f(p)|}_{\text{zero level set}}}\\[-2pt]
&+\lambda_n\mdata{\underbrace{\left(1-\cos(\pi (\nabla f(p)),\pi(n(p)))\right)}_{\text{in-plane normal alignment}}}
\Big],
\end{aligned}
\label{eq:surface-loss}
\end{equation}
where $\partial y$ is the annotated contour of each slice and $n(p)$ its in-plane normal.
The first term constraints the zero level set on the contour, while the second aligns normals after projecting onto the slice plane with $\pi (\cdot)$ because a slice does not observe the through-plane tilt of an oblique vessel.

\paragraph{Curvature from the SDF Hessian.}
Although, 
$\tdata{$\mathcal L_\text{data}$}$ 
and $\teik{$\mathcal L_\text{eik}$}$
provide supervision and enforce SDF properties, respectively, in observed regions, 
they fail to determine surface geometry in unobserved regions.
This limitation motivates us to exploit local curvature prior from SDF Hessian.
Since, for a valid SDF, $\lVert\nabla f\rVert=1$, differentiating $\nabla f^\top\nabla f=1$ yields $H(x)n(x)=0$ along the surface normal $n(x)$.
Thus, $n(x)$ is an eigenvector of $H(x)$ with eigenvalue zero~\cite{wang2023nsh}, 
while the remaining tangent directions and eigenvalues can be obtained by projecting the Hessian onto the tangent plane~\cite{kindlmann2003curvature,novello_exploring_2022,dong2024neurcadrecon,yin2025flatcad}:
\begin{equation}
S(x)=\frac{\overbrace{(I-nn^\top)}^{\text{tangent projector }P}H(x)\,(I-nn^\top)}{\lVert\nabla f(x)\rVert}.
\label{eq:shape-operator}
\end{equation}
The tangential eigenvectors of $S(x)$ yields the principal curvatures with eigenvalues $\kappa_1,\kappa_2$, which are used to define the mean and Gaussian curvature:
\begin{equation}
\mtube{\underbrace{H_m=\tfrac12\operatorname{tr}S}_{\text{mean curv.\ }(\kappa_1+\kappa_2)/2}},\qquad
\mtube{\underbrace{K=\tfrac12\!\left((\operatorname{tr}S)^2-\lVert S\rVert_F^2\right)}_{\text{Gaussian curv.\ }\kappa_1\kappa_2}}.
\label{eq:curvature-invariants}
\end{equation}

\subsection{Proposed Hessian tube prior}
\label{sec:tube}
\label{sec:weight}
\paragraph{Why other priors fail on vessels?}
Having established all the geometrical constraints now, it's easier to understand why existing regularizers fail on vessels, and
\cref{fig:prior_prop} shows how
second-order priors defined in \cref{eq:shape-operator,eq:curvature-invariants} 
behaves on vessels.
For an exact SDF, $Hn=0$, so $\det H=\kappa_1 \kappa_2=0$,
which explains why NSH~\cite{wang2023nsh} vanishes on tubes, spheres, webs, and sheets alike (\cref{fig:prior_prop}c).
A cylindrical vessel of radius $r$ 
 has $(\kappa_1,\kappa_2)=(1/r,0)$ and
$|\ttube{$H_m$}|=1/(2r)$, so penalizing $|\ttube{$H_m$}|$~\cite{li2023neuralangelo} hurts thin vessels 
(\cref{fig:prior_prop}b).
Gaussian curvature satisfies $K=0$ on a cylinder, but also vanishes on planar sheets and webs.

\paragraph{Scale-invariant tubular score.}
To overcome these limitations, we take inspiration from differential geometry~\cite{novello_exploring_2022,koenderink1992surface,goldman_curvature_2005}, and propose a curvature ratio that acts on any tubular geometry independent of vessel radius.
Recall that a vessel is a locally cylindrical surface that bends around its cross-section and remains straight along its axis.
Its Gaussian curvature ($\ttube{$K=\kappa_1\kappa_2$}$) 
is therefore zero
on a tube of any radius $r$,
and $1/r^2$ on a sphere.
However, both $\ttube{$K$}$
and $H_m^2$
scales as $1/r^2$, so naively regularizing 
either of them
would disproportionately penalize 
a non-tubular distortion on a 1-voxel branch 
significantly more compared to 
the same distortion on a 10-voxel trunk.
Therefore, combining them in a dimensionless ratio (\cref{eq:tube-score}) removes the dependence on $r$, while retaining the sign and relative magnitude of $K$.
Intitutively, this ratio
measures how much the surface curves in \emph{both} directions relative to how much it curves \emph{overall}~\cite{koenderink1992surface}.
The ratio blows up where $H_m\approx0$ 
(\eg, when $\kappa_1=\kappa_2=0$ on flat and saddle-like regions),
so we add a stablizer $\varepsilon$ to $H_m$.
A constant $\varepsilon$ would break the invariance, since it would bias $H_m^2$ toward thick vessels, where $H_m^2\sim1/r^2$ is small.
So $\varepsilon$ scales with local radius:
\begin{gather}
\mtube{s(x)}=\frac{\mtube{\overbrace{K(x)}^{\text{$0$ on tubes ($\kappa_2=0$)}}}}{\mtube{\underbrace{H_m(x)^2}_{\text{cancels $1/r^2$ scale}}}+\mmod{\underbrace{\varepsilon(x)}_{\text{adaptive stabilizer}}}},
\label{eq:tube-score}\\ 
\mmod{\varepsilon(x)=\frac{c_\varepsilon}{r_\text{loc}(x)^2}}, 
r_\text{loc}(x)=\operatorname{clamp}\!\Big(\underbrace{\tfrac{1}{2|H_m(x)|}}_{\text{local radius}},\,\tfrac{r_\text{est}}{2},\,r_\text{big}\Big),
\label{eq:adaptive-epsilon}
\end{gather}
where $c_\varepsilon$ is a constant set to $0.01$, $r_\text{est}$ and $r_\text{big}$ are the median and maximum in-plane radii on $\tdata{$\Omega_\text{obs}$}$.
As shown in the \cref{fig:prior_prop}d, $\ttube{$s(x)=0$}$ on a tube,
$\ttube{$s(x)\approx 1$}$ on a sphere,
and $\ttube{$s(x)<0$}$ at saddle bifurcations.

The score still fails in two cases.
First, at bifurcations ($s<0$), a quadratic penalty would round sharp vessel junctions into bulbs so we penalize them linearly using Huber.
Second, on flat sheets $s=0$ similar to a tube, so we add a penalty term for flat sheets as:
\begin{equation}
\begin{aligned}
e_\text{tube}(x)
&=\mtube{\underbrace{w(s)\operatorname{Huber}_\delta\!\left(s(x)\right)}_{\text{penalizes blobs ($s\approx 1$); linear at junctions ($s<0$)}}}\\ 
&\quad+\msheet{\underbrace{\lambda_\text{sh}\operatorname{ReLU}\!\left(1-2r_\text{big}|H_m(x)|\right)^2}_{\text{anti-sheet barrier: penalizes webs ($|H_m|<1/(2r_\text{big})$)}}},
\end{aligned}
\label{eq:tube-energy}
\end{equation}
where $w(s)=w_\text{sad}$ for $s<0$ and $1$ otherwise.
The anti-sheet term activates when $H_m<1/(2r_\text{big})$, minimum mean curvature of the widest observed vessel. 
It penalizes regions flatter than the widest observed vessels.

\paragraph{Observation-aware spatial modulation.}
\Cref{eq:tube-energy} defines an intrinsic geometric prior irrespective of domain $\Omega$.
Under sparse supervision, however, applying this prior uniformly would also regularize the observed vessel contours 
of $\tdata{$\Omega_\text{obs}$}$, essentially competing with $\tdata{$\mathcal L_\text{data}$}$ defined in \cref{eq:occupancy-loss,eq:surface-loss}.
Hence, we modulate its influence smoothly with distance from the observed slices as:
\begin{equation}
\begin{aligned}
\mmod{g(x)}&=\mmod{\underbrace{1-\exp\!\left[-(d_\text{obs}(x)/\sigma_g)^2\right]}_{\text{$0$ on observed slices, $\to 1$ in gaps}}},\\[-2pt]
\mtube{\mathcal L_\text{tube}}&=\mathbb E_{x\in X_\text{shell}}\,\mmod{g(x)}\,\mtube{e_\text{tube}(x)},
\end{aligned}
\label{eq:spatial-weight}
\end{equation}
where $d_\text{obs}(x)$ is the Euclidean distance to the nearest observed slice.
This 
constrains $\mtube{e_\text{tube}(x)}$ to act only in missing regions between slices.
Furthermore, since $\mtube{e_\text{tube}(x)}$ acts near the surface $X_\text{shell}$, it does not suppress any floaters that may arise in the missing background.
Therefore,
to suppess any floaters we introduce the modulator $\mmod{g(x)}$ in the
regularizer proposed in~\cite{vesselsdf2025}, as:
\begin{multline}
\mvs{\mathcal L_\text{VS}}
=\mvs{\underbrace{\mathbb E_{x:d(x,\Sigma)>d_\text{far}}e^{-\beta|f(x)|}}_{\text{far-field floater suppression}}}\\ 
+\mathbb E_x\!\Big[
\mvs{\underbrace{\left(1-e^{-|f(x)|/\sigma_s}\right)}_{\text{off-surface weight}}}
\mmod{\underbrace{g(x)}_{\text{gate}}}\,
\mvs{\underbrace{\frac{\lVert\nabla f(x)-\nabla f(x+\xi)\rVert^2}{\delta_\xi^2}}_{\text{gradient smoothing}}}
\Big],
\label{eq:vesselsdf-loss}
\end{multline}
with observed boundary voxels $\Sigma$ and $\xi\sim\mathcal N(0,\delta_\xi^2I)$.
The far-field term remains active throughout the unobserved background, while $\mmod{g(x)}$ modulates the gradient-smoothing term near the observed slices, 
resulting in full objective term: 
\begin{equation}
\mathcal L
=\mdata{\underbrace{\mathcal L_\text{data}}_{\text{slices}}}
+\lambda_\text{eik}\meik{\underbrace{\mathcal L_\text{eik}}_{\text{SDF}}}
+\lambda_\text{tube}\mtube{\underbrace{\mathcal L_\text{tube}}_{\text{tube prior}}}
+\lambda_\text{VS}\mvs{\underbrace{\mathcal L_\text{VS}}_{\text{off-surface}}}.
\label{eq:full-objective}
\end{equation}

\section{Experiments}
\label{sec:experiments}
We conduct experiments to evaluate our method for sparse reconstruction (every $k$-th slice) where $k\in\{2,4,8,16\}$, and compare it against dense reconstruction ($k=1$).
For sparse reconstruction results, we set $k=4$ unless stated otherwise, and report mean performance over 3 
runs.
We further show the utility of reconstructed samples by performing 
(un-)conditional generation of vasculatures.
We discuss each experiment in detail in the following sections.

\paragraph{Datasets.}
We evaluate 
on 7 clinical datasets spanning diverse anatomies: Circle of Willis (CoW) vessels from TopCoW MRA and CTA~\cite{yang2023topcow}; airways from AeroPath~\cite{stoverud2023aeropath} and ATM'22~\cite{zhang2023atm}; hepatic vessels from 3D-IRCADb~\cite{soler2010ircadb}; pulmonary arteries   from HiPaS~\cite{hipas2025}; and intracranial vessel and aneurysm segments from IntrA~\cite{yang2020intra}.
We also use five synthetic datasets for stress testing across tubular geometries: a thin Y-bifurcation, a helix, parallel kissing tubes, a tapering octopus, and procedural arterial trees.
Additional details are in supplementary (\cref{sec:supp-synthetic}).

\paragraph{Baselines and metrics.}
For 
reconstruction, we compare our method (\cref{eq:full-objective}) against: 
\emph{No prior} 
(\cref{eq:variational-objective}),
\emph{NSH}~\cite{wang2023nsh} ($\mathbb E_{X_\text{shell}}|\det H|$),
\emph{Mean curvature}~\cite{li2023neuralangelo} ($\mathbb E_{X_\text{shell}}|H_m|$),
\emph{VesselSDF}'s regularizer~\cite{vesselsdf2025} ($g_s\equiv 1$ in \cref{eq:vesselsdf-loss}).
We also devise a stronger baseline by combining \emph{NSH + VesselSDF}.
Following VesselTok~\cite{vesseltok2026}, we report Dice, skeleton clDice,
and Betti-0 error 
(extra components)
for samples recovered from SDF using marching cubes~\cite{lorensen1998marching} at $192^3$.
   
\paragraph{Downstream task: Vessel Generation.}
We further assess whether vessels reconstructed from sparse slices are geometrically and topologically accurate by
training a latent diffusion model (LDM)
(\cref{fig:gen-pipeline}). 
For generation, we evaluate on real CoW vessels from IntrA~\cite{yang2020intra} and synthetic VascuSynth trees~\cite{hamarneh2010vascusynth} 
, and report the performance using minimum matching distance (MMD), coverage (COV), and 1-nearest-neighbor accuracy (1-NNA).
Our two-stage LDM first encodes centerline points and local radii, and decodes a continuous SDF using an extension of VesselTok~\cite{vesseltok2026}.
The autoencoder is trained end-to-end using a weighted combination of $L_1$ and  $\text{KL}$ loss.
Then we train an LDM conditioned on vessel attributes such as radius, centerline, number of junctions, endpoints, and aneursym presence.
We follow the training and sampling recipe proposed in EDM~\cite{karras2022edm,ho2022cfg} to sample new vasculatures.
We compare against TrIND~\cite{sinha2024trind}, VesselVAE~\cite{feldman2023vesselvae}, VesselGPT~\cite{vesselgpt2025}, VesselTok~\cite{vesseltok2026}, and 3DShape2VecSet~\cite{zhang2023vecset}+EDM.

\paragraph{Implementation details.}
Each SDF is realized as a 4 layer, 256-unit softplus MLP with Fourier features,
trained for 3,000 iterations using Adam~\cite{adam} with a learning rate of $10^{-4}$.
Optimizing an SDF takes $\approx$150s on an H200 GPU.
We list empirically selected hyperparameters in \cref{tab:hyperparams}.

\section{Results}
\label{sec:results}
\paragraph{Reconstruction across anatomies.}
\label{sec:recon}
\begin{table*}[!t]
\centering
\scriptsize
\begin{threeparttable}
\begin{adjustbox}{max width=\linewidth}
\begin{tabular}{@{}c@{\hspace{3pt}}lcccccccc}
\toprule
 & & \multicolumn{2}{c}{CoW MRA} & \multicolumn{2}{c}{CoW CTA} & \multicolumn{2}{c}{AeroPath} & \multicolumn{2}{c}{IntrA}\\\cmidrule(lr){3-4}\cmidrule(lr){5-6}\cmidrule(lr){7-8}\cmidrule(lr){9-10}
 & Method & Dice$\uparrow$ & clDice$\uparrow$ & Dice$\uparrow$ & clDice$\uparrow$ & Dice$\uparrow$ & clDice$\uparrow$ & Dice$\uparrow$ & clDice$\uparrow$\\
\midrule
\multirow{2}{*}{\rotatebox[origin=c]{90}{\scriptsize Dense}} & No prior & 0.981 & 0.992 & 0.981 & 0.996 & 0.989 & 0.966 & 0.993 & 0.999\\
 & \textbf{Ours} & $0.982_{\textcolor[HTML]{1E8449}{+0.1\%}}$ & $0.992_{\textcolor{gray}{\pm0.0\%}}$ & $0.981_{\textcolor{gray}{\pm0.0\%}}$ & $0.996_{\textcolor{gray}{\pm0.0\%}}$ & $0.989_{\textcolor{gray}{\pm0.0\%}}$ & $0.964_{\textcolor[HTML]{C0392B}{-0.2\%}}$ & $0.993_{\textcolor{gray}{\pm0.0\%}}$ & $1.000_{\textcolor[HTML]{1E8449}{+0.1\%}}$\\[1.5pt]
\cdashline{1-10}[1.5pt/1.5pt]\noalign{\vskip 1.5pt}
\multirow{5}{*}{\rotatebox[origin=c]{90}{\scriptsize Sparse}} & No prior & 0.777 & 0.856 & 0.739 & 0.872 & 0.917 & 0.735 & 0.923 & 0.979\\
 & NSH~\cite{wang2023nsh} & 0.789 & \cellcolor{tabsecond}0.875 & 0.747 & \cellcolor{tabsecond}0.880 & 0.911 & \cellcolor{tabsecond}0.744 & 0.930 & 0.986\\
 & VesselSDF reg.~\cite{vesselsdf2025} & 0.797 & 0.863 & 0.767 & 0.866 & \cellcolor{tabsecond}0.924 & 0.732 & 0.954 & \cellcolor{tabfirst}0.989\\
 & (NSH + VesselSDF) & \cellcolor{tabsecond}0.800 & 0.862 & \cellcolor{tabsecond}0.771 & 0.874 & 0.915 & 0.727 & \cellcolor{tabsecond}0.956 & \cellcolor{tabsecond}0.987\\
 & \textbf{Ours} & \cellcolor{tabfirst}$0.824_{\textcolor[HTML]{146B3A}{+6.0\%}}$ & \cellcolor{tabfirst}$0.899_{\textcolor[HTML]{146B3A}{+5.0\%}}$ & \cellcolor{tabfirst}$0.786_{\textcolor[HTML]{146B3A}{+6.4\%}}$ & \cellcolor{tabfirst}$0.902_{\textcolor[HTML]{146B3A}{+3.4\%}}$ & \cellcolor{tabfirst}$0.934_{\textcolor[HTML]{146B3A}{+1.8\%}}$ & \cellcolor{tabfirst}$0.763_{\textcolor[HTML]{146B3A}{+3.8\%}}$ & \cellcolor{tabfirst}$0.958_{\textcolor[HTML]{146B3A}{+3.8\%}}$ & \cellcolor{tabfirst}$0.989_{\textcolor[HTML]{146B3A}{+1.0\%}}$\\
\bottomrule
\end{tabular}

\end{adjustbox}
\caption{\textbf{Reconstruction on real datasets} under sparse ($k=4$) and dense ($k=1$) supervision, reported as mean over 3 random seeds. 
We report the relative gain of our method over ``no prior'' as subscript.
\colorbox{tabfirst}{best} and \colorbox{tabsecond}{second-best} result per column at $k=4$.
Results on all seven datasets are in \cref{tab:recon-full}.}
\label{tab:recon}
\end{threeparttable}
\end{table*}
\vspace{-0.5em}

\begin{figure}[!t]
\centering
\includegraphics[width=\linewidth]{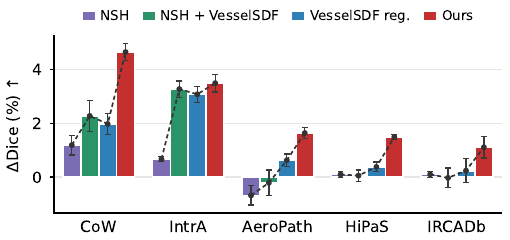}
\caption{\textbf{Quantitative comparison of relative Dice change over ``no prior''
} reported as
mean 
over 3 seeds.
Our method consistently improves over ``no prior'', while baseline methods even hurt the performance on challenging 
airway datasets.
}
\label{fig:recon-trend}
\end{figure}
\Cref{tab:recon,fig:recon-trend} compares sparse ($k=4$) and dense ($k=1$) reconstruction across 
datasets spanning cerebral and pulmonary arteries, airways, and blood vessels.
Under sparse supervision (\cref{fig:recon-trend}),
ours
obtains the best 
Dice and clDice on all datasets, 
showcasing superior reconstruction and topological accuracy.
As seen in \cref{tab:recon}, our 
method
improves Dice over no prior by $1.8$--$6.4\%$ and clDice by $1.0$--$5.0\%$. 
Relative to the strongest baseline (NSH), ours improves Dice by $0.2$--$3.0\%$ and clDice by $2.7\%$.
Although the gains over the baseline appear low, 
a surface quality analysis (\cref{tab:supp-surface}) 
shows that
our method improves smoothness by $22\%$,
and the vessel's radius remains
similar to GT's.
Specifically, unlike baseline regularizers, ours does not lead to extreme thickening or thinning of vessels around junctions and missing regions,
resulting in a 
lower 
radius error of $0.42$ voxels 
(\vs NSH/ VesselSDF's 0.45/ 0.47).

Moreover, under dense supervision ($k=1$), ours remains within $0.1\%$ Dice of no prior, which suggests that our observation-aware spatial modulation (\mmod{g(x)}) preserves the geometry already constrained by observed slices (\cref{eq:variational-objective}).
Additional quantitative results are in \cref{tab:recon-full,tab:k-ablation-dataset} and qualitative results in \cref{fig:recon-real,fig:recon-synthetic}.

\begin{figure}[!t]
\centering
\includegraphics[width=0.9\linewidth]{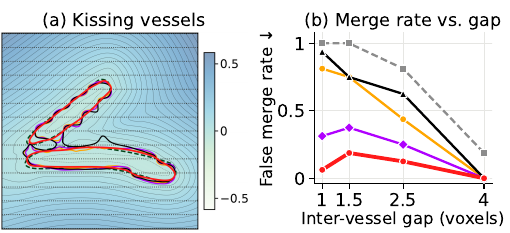}
\caption{\textbf{Learned SDF cross-sections ($k=4$)  and false merges of parallel vessels.}
(a) kissing vessels: zero level of the learned SDF for
\textcolor[HTML]{FFA600}{\textbf{no prior}} (Dice 0.857),
\textcolor[HTML]{B000FF}{\textbf{NSH}} (0.860),
\textbf{VesselSDF} (0.881), and
\textcolor[HTML]{FF1A1A}{\textbf{ours}} (0.933); dashed green is GT and dotted lines mark the observed slices.
(b) False merge rate of parallel tubes vs.\ separation gap, with \textcolor[HTML]{8C8C8C}{\textbf{mean curvature}} (dashed) as an additional baseline.
Without a prior the kissing vessels merge between observed slices; our prior keeps them separate down to a 1-voxel gap.}
\label{fig:toy-field}
\label{fig:kissing}
\end{figure}

\paragraph{Resolving geometry in between slices.}
\Cref{fig:toy-field} shows how each prior resolves geometric ambiguity between the observed planes.
As seen in \cref{fig:toy-field}a, unlike baseline methods, ours does not
shrink, bulges,
or merges nearby vessels.
Specifically,
our prior improves Dice from $0.676$ to $0.802$ on the Y-bifurcation (\cref{fig:ref_toy_field}), compared with $0.726$ for NSH~\cite{wang2023nsh}, and from $0.857$ to $0.933$ on the kissing vessels while keeping them separate (\cref{fig:recon-synthetic,fig:toy-field}a), 
even when the vessel surfaces are $1-4$ voxels apart.
\Cref{fig:toy-field}b shows how our method only merges $6\%$ of vessel pairs, compared with $31$--$100\%$ for the baselines.
These results suggest that 
the tube and anti-sheet terms penalize the saddle necks and planar webs that form these false connections.

\begin{table}[!t]
\centering
\scriptsize
\setlength{\tabcolsep}{2.2pt}
\begin{threeparttable}
\begin{adjustbox}{width=\linewidth}
\begin{tabular}{l|cccc|c|c}
\toprule
 & \multicolumn{4}{c|}{Sparse ($k=4$) Dice$\uparrow$} & $k=1$ & Kissing \\
Objective & CoW MRA & CoW CTA & Airway & IntrA & Dice$\uparrow$ & Merge$\downarrow$ \\
\midrule
$\mdata{\mathcal L_\text{data}}+\meik{\mathcal L_\text{eik}}$ (no prior) & 0.777 & 0.739 & 0.914 & 0.923 & \cellcolor{tabsecond}0.977 & \cellcolor{tabsecond}71\%\\
$\;+\,\mvs{\mathcal L_\text{VS}^\text{far}}$ & 0.781 & 0.742 & 0.914 & 0.924 & \cellcolor{tabfirst}0.978 & 81\%\\
$\;+\,\mvs{\mathcal L_\text{VS}^\text{far}}+\mtube{\mathcal L_\text{tube}}$, fixed $\varepsilon$ & 0.799 & 0.761 & 0.918 & 0.939 & 0.976 & \cellcolor{tabfirst}8\%\\
$\;+\,\mvs{\mathcal L_\text{VS}^\text{far}}+\mtube{\mathcal L_\text{tube}}$, $\mmod{\varepsilon(x)}$ & 0.806 & 0.767 & 0.920 & 0.946 & \cellcolor{tabfirst}0.978 & \cellcolor{tabfirst}8\%\\
$\mathcal L$ (\cref{eq:full-objective}), $\mmod{g}\equiv 1$ & \cellcolor{tabsecond}0.819 & \cellcolor{tabfirst}0.788 & \cellcolor{tabsecond}0.926 & \cellcolor{tabfirst}0.961 & 0.923 & \cellcolor{tabfirst}8\%\\
$\mathcal L$ (\cref{eq:full-objective}), $\mmod{g(x)}$ (\textbf{Ours}) & \cellcolor{tabfirst}0.822 & \cellcolor{tabsecond}0.787 & \cellcolor{tabfirst}0.929 & \cellcolor{tabsecond}0.958 & \cellcolor{tabsecond}0.977 & \cellcolor{tabfirst}8\%\\
\bottomrule
\end{tabular}

\end{adjustbox}
\caption{\textbf{Ablation on loss terms} across clinical datasets and parallel-vessel merge rate. $\mathcal L_\text{VS}^\text{far}$: far-field term of \cref{eq:vesselsdf-loss} only. $g\equiv1$ refers to no observation-aware spatial modulation.}
\label{tab:ablation}
\end{threeparttable}
\end{table}
\vspace{-1em}

\paragraph{Ablation on Loss and Sparsity.}
\Cref{tab:ablation} shows the contribution of each term in~\cref{eq:full-objective} and its importance in reconstruction.
Using only the off-surface floater penalty without our Hessian tube prior barely improves Dice over no prior ($+0.002$) and merges $81\%$ of adjacent parallel vessels.
Adding the tube prior with a fixed stabilizer improves Dice by $0.016$ and reduces the merge rate to $8\%$; the adaptive stabilizer (\cref{eq:adaptive-epsilon}) adds another $0.006$ Dice, and the full objective (\cref{eq:full-objective}) leads to a total gain of $0.036$.
Crucially, without spatial modulation, dense-supervision Dice falls from $0.977$ to $0.923$, while our method restores it
to $0.977$.

\begin{figure}[!t]
\centering
\includegraphics[width=\linewidth]{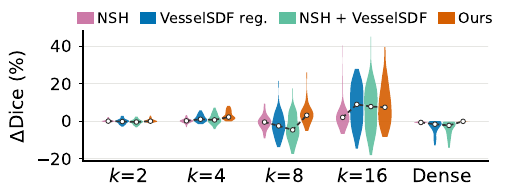}
\caption{\textbf{Relative Dice change over ``no prior'' across slice spacings $k$}
($\Delta$Dice, \%), shown as per-case distributions over all 7 real datasets.
Ours improves Dice at every $k$, and stays at par with ''no prior`` under dense supervision ($k=1$).
Unlike~\paper, existing methods hurt dense reconstruction, suggesting the importance of observation-aware spatial modulation.}
\label{fig:spacing}
\end{figure}

Furthermore, \cref{fig:spacing} shows that
across $k\in\{2,4,8,16\}$, our method improves Dice in every setting, although the gain narrows at $k=16$ when tortuous branches can fall entirely between observed slices. 
Dice
for $k=4$
without any regularization requires annotating approx. every 3-rd slice, 
suggesting that our method reduces required annotations by $11$--$36\%$.
Moreover, 
\cref{fig:energy} shows lower tubular energy  
for reconstruction with our prior 
compared to the baselines,
thereby, preventing any
slice banding, bulging and floaters.

\begin{table}[!t]\centering\scriptsize\setlength{\tabcolsep}{3pt}
\begin{threeparttable}
\begin{adjustbox}{max width=\linewidth}
\begin{tabular}{lcccc}\toprule
& Dense & \multicolumn{2}{c}{Sparse ($k=4$)} & \\\cmidrule(lr){3-4}
Dataset & Reconstruction & No prior & Ours & Matching $k$$\downarrow$\\\midrule
CoW CTA~\cite{yang2023topcow} & 0.981 & 0.739 & $0.786_{\textcolor[HTML]{1E8449}{+6.4\%}}$ & 3.3\\
CoW MRA~\cite{yang2023topcow} & 0.981 & 0.777 & $0.824_{\textcolor[HTML]{1E8449}{+6.0\%}}$ & 3.3\\
IntrA~\cite{yang2020intra} & 0.993 & 0.923 & $0.958_{\textcolor[HTML]{1E8449}{+3.8\%}}$ & 2.6\\
AeroPath~\cite{stoverud2023aeropath} & 0.989 & 0.917 & $0.934_{\textcolor[HTML]{1E8449}{+1.8\%}}$ & 3.2\\
HiPaS~\cite{hipas2025} & 0.976 & 0.879 & $0.893_{\textcolor[HTML]{1E8449}{+1.7\%}}$ & 3.5\\
ATM'22~\cite{zhang2023atm} & 0.987 & 0.905 & $0.919_{\textcolor[HTML]{1E8449}{+1.5\%}}$ & 3.4\\
IRCADb~\cite{soler2010ircadb} & 0.957 & 0.862 & $0.873_{\textcolor[HTML]{1E8449}{+1.3\%}}$ & 3.5\\
\bottomrule\end{tabular}

\end{adjustbox}
\caption{\textbf{Annotation efficiency.}
Our method improves Dice over ``no prior'' on all real datasets.
Without a prior, matching our $k=4$ Dice requires annotating approx. every 3-rd slice.
Dense Reconstruction is the no-prior fit with every slice annotated ($k=1$).
}
\label{tab:efficiency}
\end{threeparttable}
\end{table}

\begin{table}[t]
\centering
\scriptsize
\begin{threeparttable}
\begin{adjustbox}{ width=\linewidth}
\begin{tabular}{lcccc}\toprule
Autoencoder & clDice$\uparrow$ & CD$\times10^3\downarrow$ & $|\Delta\beta_0|\downarrow$ & $|\Delta\beta_1|\downarrow$\\\midrule
VesselTok~\cite{vesseltok2026} & 0.504 & 118 & 18.1 & \cellcolor{tabsecond}4.8\\
3DShape2VecSet-style~\cite{zhang2023vecset} & \cellcolor{tabsecond}0.838 & \cellcolor{tabsecond}15.0 & \cellcolor{tabsecond}3.8 & 39.7\\
\textbf{Ours} & \cellcolor{tabfirst}0.986 & \cellcolor{tabfirst}3.5 & \cellcolor{tabfirst}0.01 & \cellcolor{tabfirst}0.84\\\bottomrule
\end{tabular}

\end{adjustbox}
\caption{\textbf{Autoencoding unseen IntrA segments}.
\colorbox{tabfirst}{best} and \colorbox{tabsecond}{second-best} result per column.
}
\label{tab:ae}
\end{threeparttable}
\end{table}

\paragraph{Learning vessel distributions.}
\label{sec:gen}
We next test whether 
the reconstructed vessels at $k=4$ (using $75\%$ fewer annotations)
retains enough geometrical and topological accuracy to train a 3D vessel generation model.
\Cref{tab:ae} shows that conditioning on centerline radii (from sparsely-reconstructed vessels) and decoding an SDF enables our autoencoder to reconstruct vessels accurately ($0.986$ clDice, $0.01$ extra pieces), whereas VesselTok's fixed-radius 
decoder~\cite{vesseltok2026} fragments vessels into 
$18.1$ extra
pieces and 3DShape2VecSet~\cite{zhang2023vecset} introduces  $39.7$ false loops.

\begin{table}[t]
\centering
\scriptsize
\setlength{\tabcolsep}{3pt}
\begin{threeparttable}
\begin{adjustbox}{width=\linewidth}
\begin{tabular}{lcccccc}\toprule
 & \multicolumn{3}{c}{IntrA} & \multicolumn{3}{c}{VascuSynth}\\\cmidrule(lr){2-4}\cmidrule(lr){5-7}
Method & MMD$\downarrow$ & COV$\uparrow$ & 1-NNA$\rightarrow$50 & MMD$\downarrow$ & COV$\uparrow$ & 1-NNA$\rightarrow$50 \\\midrule
TrIND~\cite{sinha2024trind} & 7.60 & 0.58 & 93.3 & 7.98 & \cellcolor{tabfirst}0.90 & 62.7 \\
VesselVAE~\cite{feldman2023vesselvae} & 6.32 & 0.30 & 84.6 & 12.04 & 0.04 & 95.5 \\
VesselGPT~\cite{vesselgpt2025} & 5.78 & 0.44 & 69.3 & 7.57 & 0.81 & \cellcolor{tabsecond}56.3 \\
VesselTok~\cite{vesseltok2026} + EDM & 8.57 & 0.03 & 98.9 & 7.86 & 0.46 & 67.0 \\
3DShape2VecSet~\cite{zhang2023vecset} + EDM & \cellcolor{tabsecond}4.97 & \cellcolor{tabsecond}0.66 & \cellcolor{tabsecond}63.7 & \cellcolor{tabfirst}7.37 & 0.76 & 65.5 \\
\textbf{Ours} & \cellcolor{tabfirst}4.96 & \cellcolor{tabfirst}0.77 & \cellcolor{tabfirst}58.0 & \cellcolor{tabsecond}7.53 & \cellcolor{tabsecond}0.84 & \cellcolor{tabfirst}54.1 \\\bottomrule
\end{tabular}

\end{adjustbox}
\caption{\textbf{Unconditional generation on IntrA and VascuSynth} 
reported as mean over 3 seeds.
\colorbox{tabfirst}{best} and \colorbox{tabsecond}{second-best} result per column; For 1-NNA, 50\% is ideal.}
\label{tab:gen}
\label{tab:vasc}
\end{threeparttable}
\vspace{-1.5em}
\end{table}

\paragraph{Unconditional Generation.}
\Cref{tab:gen} shows unconditional generation results from our model on IntrA~\cite{yang2020intra}, a real CoW dataset, and VascuSynth~\cite{hamarneh2010vascusynth}, a synthetic dataset.
On IntrA~\cite{yang2020intra}, our generator achieves the best MMD ($4.96$), coverage ($0.77$), and 1-NNA ($58.0\%$ 
compared to the baseline methods,
while maintaining nearly fully-connected vessels ($\beta_0=1.21$).
On VascuSynth~\cite{hamarneh2010vascusynth} 
our method
performs at par with baselines on all metrics except for 1-NNA (\cref{tab:gen}),
which shows that it's generated samples mimic test distribution closely.
This property is visible in \cref{fig:vasc}, that shows baseline methods either suffer from memorization (VesselGPT~\cite{vesselgpt2025}), low fidelity (VesselTok~\cite{vesseltok2026}, TrIND~\cite{sinha2024trind}) or diversity (3DShape2VecSet~\cite{zhang2023vecset}).

\paragraph{Attribute-controlled Vessel Synthesis.}

\begin{figure}[t]
\centering
\includegraphics[width=0.95\linewidth]{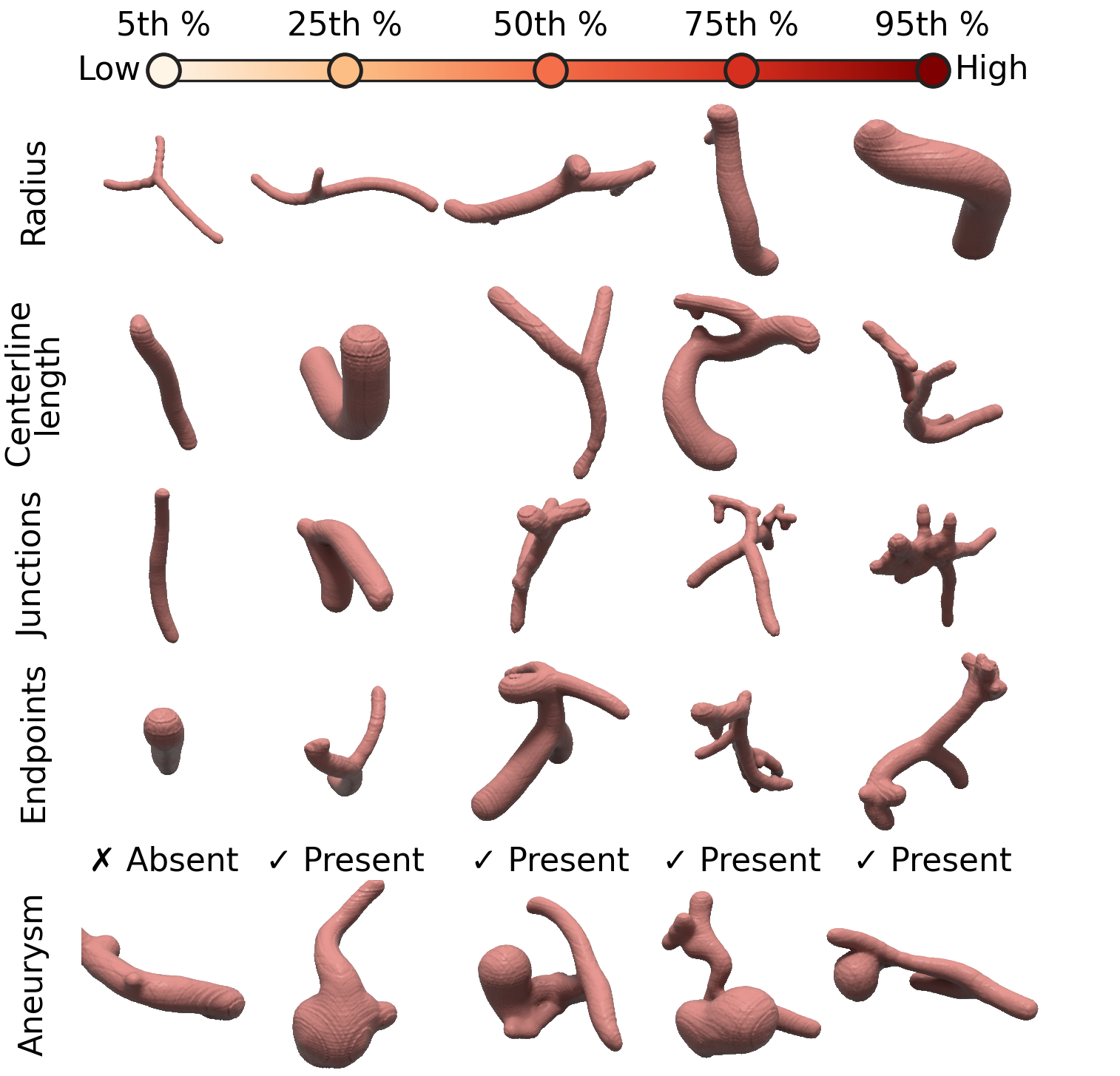}
\caption{\textbf{Attribute-controlled generation on IntrA.}
Top four rows vary one target attribute from the 5th to the 95th percentile; the bottom row conditions on aneurysm absence \vs presence.}
\label{fig:gen-control}
\end{figure}

\Cref{fig:gen-control} shows the generated vessels from IntrA~\cite{yang2020intra} by varying 1 attribute at a time,
\eg, radius or length.
These results show that our generator is capable of 
faithfully controlling vessel attributes: radius, length, number of bifurcations and aneurysm bulging.
Unlike baseline methods that model fixed-radius (VesselTok) or only support graphs, and require post-processing to recover a vessel 
(VesselVAE/ VesselGPT),
ours offers fine-grained control on generation, and requires no post-processing to recover the vessel surface.
\section{Conclusion and limitations}
\label{sec:conclusion}
\paragraph{Conclusion.}
We introduced a 
scale-invariant Hessian prior on neural SDFs for 3D vascular reconstruction from sparse 2D slice annotations.
Specifically, we posited normalizing Gaussian curvature by squared mean curvature promotes tubular geometry irrespective of radius, and in combination with an anti-sheet term penalizes planar sheets, and the off-surface term suppresses floaters.
Across 
both synthetic and real clinical datasets,
our method improved sparse reconstruction, reduced false merging of parallel vessels
while requiring 
fewer annotations.
Additionally,
we 
demonstrated 
the downstream use of 
sparsely reconstructed vessels for 
diffusion-based 
controllable 3D vessel synthesis.

\paragraph{Limitations and future work.}
As a local curvature prior, our method 
cannot enforce global connectivity across wide unobserved gaps;
using global learned prior may help.
Conditioning controls global 
vessel attributes
but local properties like tortuosity 
may
require
classifier guidance~\cite{dhariwal2021diffusion}.
{
    \small
    \bibliographystyle{ieeenat_fullname}
    \bibliography{main}
}
\clearpage
\appendix
\maketitlesupplementary
\setcounter{figure}{0}\setcounter{table}{0}\setcounter{equation}{0}
\renewcommand{\thefigure}{A\arabic{figure}}\renewcommand{\theHfigure}{A\arabic{figure}}
\renewcommand{\thetable}{A\arabic{table}}\renewcommand{\theHtable}{A\arabic{table}}
\renewcommand{\theequation}{A\arabic{equation}}\renewcommand{\theHequation}{A\arabic{equation}}

This supplement provides reconstruction results on additional datasets, geometric analyses, implementation details, and generation results referenced in the main paper.

\section{Additional reconstruction results}
\begin{table*}[ht]\centering\scriptsize\setlength{\tabcolsep}{2.2pt}
\begin{threeparttable}
\begin{adjustbox}{width=\textwidth}
\begin{tabular}{lcccccccccccc}
\toprule
 & \multicolumn{3}{c}{CoW MRA} & \multicolumn{3}{c}{CoW CTA} & \multicolumn{3}{c}{AeroPath} & \multicolumn{3}{c}{ATM'22}\\\cmidrule(lr){2-4}\cmidrule(lr){5-7}\cmidrule(lr){8-10}\cmidrule(lr){11-13}
Method & Dice$\uparrow$ & clDice$\uparrow$ & $|\Delta\beta_0|\downarrow$ & Dice$\uparrow$ & clDice$\uparrow$ & $|\Delta\beta_0|\downarrow$ & Dice$\uparrow$ & clDice$\uparrow$ & $|\Delta\beta_0|\downarrow$ & Dice$\uparrow$ & clDice$\uparrow$ & $|\Delta\beta_0|\downarrow$\\
\midrule
\multicolumn{13}{l}{\textit{Every 4th slice}}\\
No prior & 0.777\std{.034} & 0.856\std{.051} & 13.2\std{4.9} & 0.739\std{.053} & 0.872\std{.067} & 12.8\std{4.7} & 0.917\std{.027} & 0.735\std{.097} & 19.3\std{9.9} & \cellcolor{tabsecond}0.905\std{.029} & 0.730\std{.078} & 22.3\std{7.1}\\
NSH~\cite{wang2023nsh} & 0.789\std{.041} & \cellcolor{tabsecond}0.875\std{.054} & 6.3\std{2.0} & 0.747\std{.054} & \cellcolor{tabsecond}0.880\std{.072} & 5.7\std{3.6} & 0.911\std{.034} & \cellcolor{tabsecond}0.744\std{.102} & 8.8\std{6.0} & 0.896\std{.036} & \cellcolor{tabsecond}0.741\std{.085} & 10.4\std{5.1}\\
VesselSDF reg.~\cite{vesselsdf2025} & 0.797\std{.041} & 0.863\std{.060} & \cellcolor{tabsecond}3.2\std{2.1} & 0.767\std{.056} & 0.866\std{.064} & \cellcolor{tabsecond}3.3\std{3.1} & \cellcolor{tabsecond}0.924\std{.030} & 0.732\std{.105} & 8.0\std{5.1} & \cellcolor{tabsecond}0.905\std{.036} & 0.714\std{.090} & \cellcolor{tabsecond}10.3\std{5.9}\\
(NSH + VesselSDF) & \cellcolor{tabsecond}0.800\std{.046} & 0.862\std{.057} & \cellcolor{tabfirst}1.9\std{1.6} & \cellcolor{tabsecond}0.771\std{.068} & 0.874\std{.077} & \cellcolor{tabfirst}1.6\std{1.6} & 0.915\std{.036} & 0.727\std{.107} & \cellcolor{tabfirst}4.7\std{4.4} & 0.893\std{.042} & 0.707\std{.084} & \cellcolor{tabfirst}5.5\std{4.5}\\
\textbf{Ours} & \cellcolor{tabfirst}0.824\std{.033} & \cellcolor{tabfirst}0.899\std{.042} & 3.3\std{2.5} & \cellcolor{tabfirst}0.786\std{.053} & \cellcolor{tabfirst}0.902\std{.059} & 3.6\std{3.3} & \cellcolor{tabfirst}0.934\std{.023} & \cellcolor{tabfirst}0.763\std{.093} & \cellcolor{tabsecond}7.2\std{4.9} & \cellcolor{tabfirst}0.919\std{.029} & \cellcolor{tabfirst}0.758\std{.089} & 10.9\std{6.0}\\
\midrule
\multicolumn{13}{l}{\textit{Complete segmentation}}\\
No prior & \cellcolor{tabsecond}0.981\std{.006} & 0.992\std{.004} & 1.1\std{.5} & \cellcolor{tabfirst}0.981\std{.006} & \cellcolor{tabfirst}0.996\std{.004} & 0.8\std{.5} & \cellcolor{tabfirst}0.989\std{.003} & \cellcolor{tabfirst}0.966\std{.009} & 0.4\std{.7} & \cellcolor{tabfirst}0.987\std{.003} & \cellcolor{tabfirst}0.983\std{.008} & \cellcolor{tabfirst}0.0\std{.0}\\
NSH~\cite{wang2023nsh} & 0.973\std{.010} & \cellcolor{tabfirst}0.993\std{.004} & 1.0\std{.6} & \cellcolor{tabsecond}0.973\std{.009} & 0.994\std{.006} & \cellcolor{tabsecond}0.5\std{.3} & \cellcolor{tabsecond}0.984\std{.006} & 0.943\std{.015} & \cellcolor{tabfirst}0.1\std{.4} & \cellcolor{tabsecond}0.981\std{.006} & \cellcolor{tabsecond}0.971\std{.008} & \cellcolor{tabfirst}0.0\std{.0}\\
VesselSDF reg.~\cite{vesselsdf2025} & 0.954\std{.040} & \cellcolor{tabfirst}0.993\std{.006} & \cellcolor{tabsecond}0.6\std{.6} & 0.961\std{.030} & 0.994\std{.008} & \cellcolor{tabsecond}0.5\std{.5} & 0.970\std{.018} & 0.932\std{.019} & \cellcolor{tabfirst}0.1\std{.4} & 0.971\std{.013} & 0.954\std{.021} & \cellcolor{tabsecond}0.1\std{.4}\\
(NSH + VesselSDF) & 0.953\std{.031} & \cellcolor{tabfirst}0.993\std{.003} & \cellcolor{tabfirst}0.3\std{.4} & 0.959\std{.025} & \cellcolor{tabsecond}0.995\std{.005} & \cellcolor{tabfirst}0.2\std{.4} & 0.955\std{.032} & 0.893\std{.030} & \cellcolor{tabfirst}0.1\std{.4} & 0.958\std{.024} & 0.916\std{.038} & \cellcolor{tabfirst}0.0\std{.0}\\
\textbf{Ours} & \cellcolor{tabfirst}0.982\std{.006} & 0.992\std{.003} & 1.1\std{.4} & \cellcolor{tabfirst}0.981\std{.005} & \cellcolor{tabfirst}0.996\std{.003} & \cellcolor{tabsecond}0.5\std{.3} & \cellcolor{tabfirst}0.989\std{.003} & \cellcolor{tabsecond}0.964\std{.006} & \cellcolor{tabsecond}0.2\std{.5} & \cellcolor{tabfirst}0.987\std{.004} & \cellcolor{tabfirst}0.983\std{.007} & 0.2\std{.7}\\
\midrule\midrule
 & \multicolumn{3}{c}{IRCADb} & \multicolumn{3}{c}{HiPaS} & \multicolumn{3}{c}{IntrA} & \multicolumn{3}{c}{}\\\cmidrule(lr){2-4}\cmidrule(lr){5-7}\cmidrule(lr){8-10}
Method & Dice$\uparrow$ & clDice$\uparrow$ & $|\Delta\beta_0|\downarrow$ & Dice$\uparrow$ & clDice$\uparrow$ & $|\Delta\beta_0|\downarrow$ & Dice$\uparrow$ & clDice$\uparrow$ & $|\Delta\beta_0|\downarrow$ & & &\\
\midrule
\multicolumn{13}{l}{\textit{Every 4th slice}}\\
No prior & 0.862\std{.049} & 0.863\std{.061} & 31.0\std{12.0} & 0.879\std{.019} & 0.868\std{.033} & 88.3\std{10.1} & 0.923\std{.021} & 0.979\std{.010} & 3.6\std{1.7} & & &\\
NSH~\cite{wang2023nsh} & 0.863\std{.051} & \cellcolor{tabsecond}0.878\std{.051} & 12.8\std{5.9} & 0.880\std{.019} & \cellcolor{tabsecond}0.876\std{.026} & 37.4\std{6.3} & 0.930\std{.020} & 0.986\std{.009} & 1.0\std{1.3} & & &\\
VesselSDF reg.~\cite{vesselsdf2025} & \cellcolor{tabsecond}0.865\std{.041} & 0.868\std{.048} & \cellcolor{tabsecond}7.5\std{6.1} & \cellcolor{tabsecond}0.882\std{.023} & 0.847\std{.041} & \cellcolor{tabsecond}34.2\std{8.9} & 0.954\std{.015} & \cellcolor{tabfirst}0.989\std{.011} & \cellcolor{tabsecond}0.3\std{.5} & & &\\
(NSH + VesselSDF) & 0.862\std{.043} & 0.871\std{.047} & \cellcolor{tabfirst}3.9\std{3.7} & 0.879\std{.024} & 0.842\std{.036} & \cellcolor{tabfirst}22.2\std{5.4} & \cellcolor{tabsecond}0.956\std{.014} & \cellcolor{tabsecond}0.987\std{.015} & \cellcolor{tabfirst}0.0\std{.0} & & &\\
\textbf{Ours} & \cellcolor{tabfirst}0.873\std{.039} & \cellcolor{tabfirst}0.883\std{.048} & 10.6\std{6.3} & \cellcolor{tabfirst}0.893\std{.020} & \cellcolor{tabfirst}0.879\std{.031} & 37.8\std{8.9} & \cellcolor{tabfirst}0.958\std{.013} & \cellcolor{tabfirst}0.989\std{.007} & 0.5\std{.5} & & &\\
\midrule
\multicolumn{13}{l}{\textit{Complete segmentation}}\\
No prior & \cellcolor{tabfirst}0.957\std{.011} & \cellcolor{tabsecond}0.984\std{.008} & 4.6\std{3.3} & \cellcolor{tabsecond}0.976\std{.004} & \cellcolor{tabfirst}0.990\std{.003} & 4.9\std{1.6} & \cellcolor{tabfirst}0.993\std{.002} & 0.999\std{.002} & 0.0\std{.0} & & &\\
NSH~\cite{wang2023nsh} & \cellcolor{tabsecond}0.948\std{.013} & 0.980\std{.009} & \cellcolor{tabfirst}1.6\std{1.6} & 0.971\std{.005} & \cellcolor{tabsecond}0.986\std{.004} & 2.4\std{1.5} & \cellcolor{tabfirst}0.993\std{.002} & 0.999\std{.003} & 0.0\std{.0} & & &\\
VesselSDF reg.~\cite{vesselsdf2025} & 0.905\std{.040} & 0.941\std{.038} & \cellcolor{tabsecond}2.1\std{1.2} & 0.891\std{.028} & 0.914\std{.023} & \cellcolor{tabfirst}1.0\std{.8} & \cellcolor{tabsecond}0.991\std{.003} & 0.999\std{.002} & 0.0\std{.0} & & &\\
(NSH + VesselSDF) & 0.898\std{.041} & 0.933\std{.039} & \cellcolor{tabsecond}2.1\std{1.7} & 0.879\std{.032} & 0.902\std{.025} & \cellcolor{tabsecond}1.1\std{.6} & 0.990\std{.003} & 0.999\std{.003} & 0.0\std{.0} & & &\\
\textbf{Ours} & \cellcolor{tabfirst}0.957\std{.012} & \cellcolor{tabfirst}0.985\std{.007} & 3.5\std{3.2} & \cellcolor{tabfirst}0.977\std{.004} & \cellcolor{tabfirst}0.990\std{.004} & 6.1\std{2.1} & \cellcolor{tabfirst}0.993\std{.002} & \cellcolor{tabfirst}1.000\std{.001} & 0.0\std{.0} & & &\\
\bottomrule
\end{tabular}

\end{adjustbox}
\caption{\textbf{Reconstruction across all seven real datasets} under sparse ($k=4$) and complete ($k=1$) supervision (mean over 3 seeds). \colorbox{tabfirst}{best} and \colorbox{tabsecond}{second-best} result per column.}
\label{tab:recon-full}
\end{threeparttable}
\end{table*}

Under sparse observation, our method obtains the highest Dice across all seven clinical datasets and highest/at-par clDice across all seven.
The gain is largest on the two CoW datasets~\cite{yang2023topcow}, where vessel radii has high variation, and dense branching patterns make resolving geometry ambiguity between slices extremely challenging.
Under dense supervision, our method performs at par with the ``no-prior'' reconstruction within $0.001$ Dice on all datasets,
which suggests the importance of spatial modulation 
constraining regularization only within missing regions.

\begin{figure*}[t]
\centering
\includegraphics[width=\textwidth]{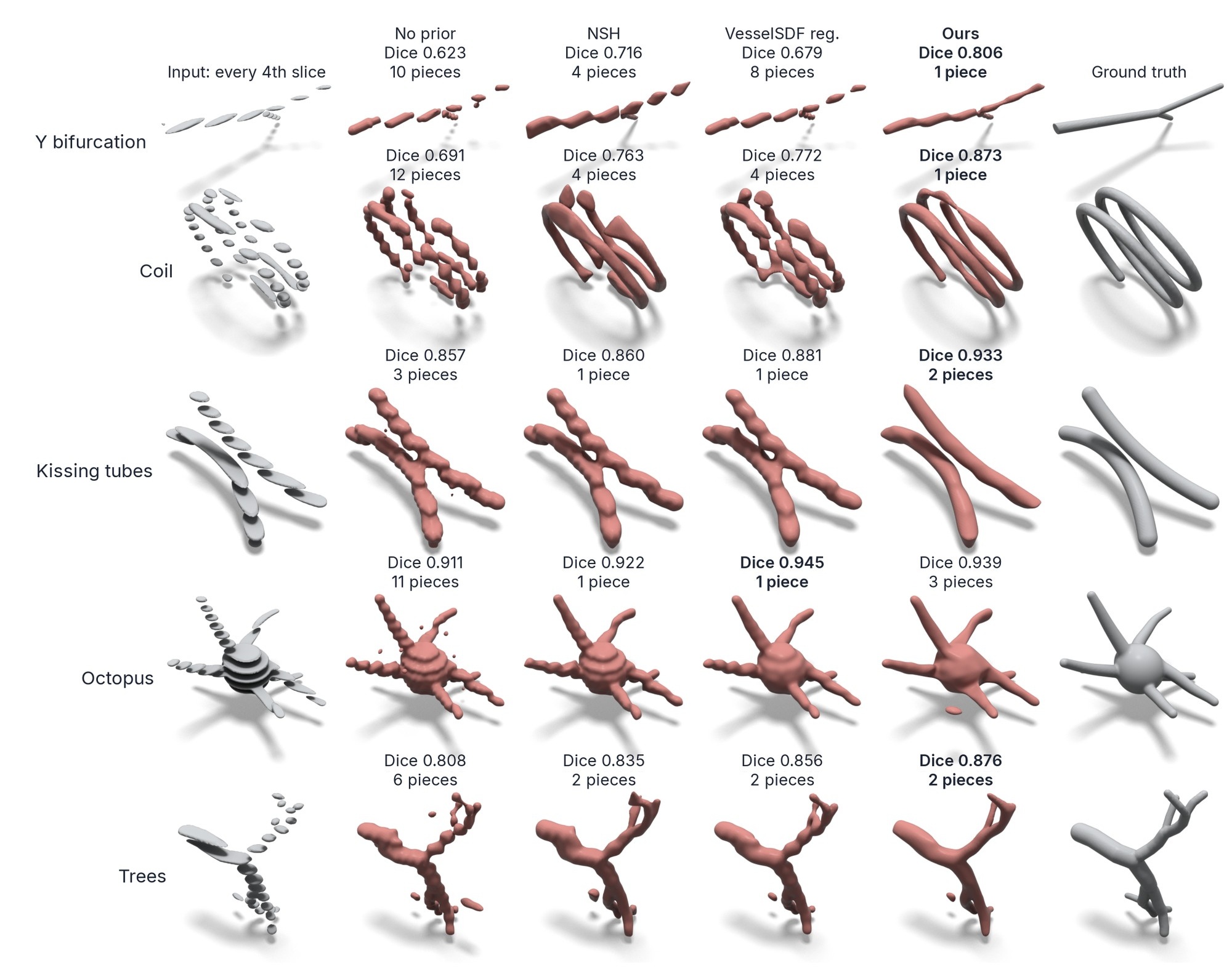}
\caption{\textbf{Qualitative reconstruction on synthetic vascular families at $k=4$.} Columns show the observed slices, reconstructions without a prior, NSH, VesselSDF regularization, ours, and the ground truth. Dice and the number of connected pieces are reported for each reconstruction.}
\label{fig:recon-synthetic}
\end{figure*}

\begin{figure*}[!t]
\centering
\includegraphics[width=\linewidth]{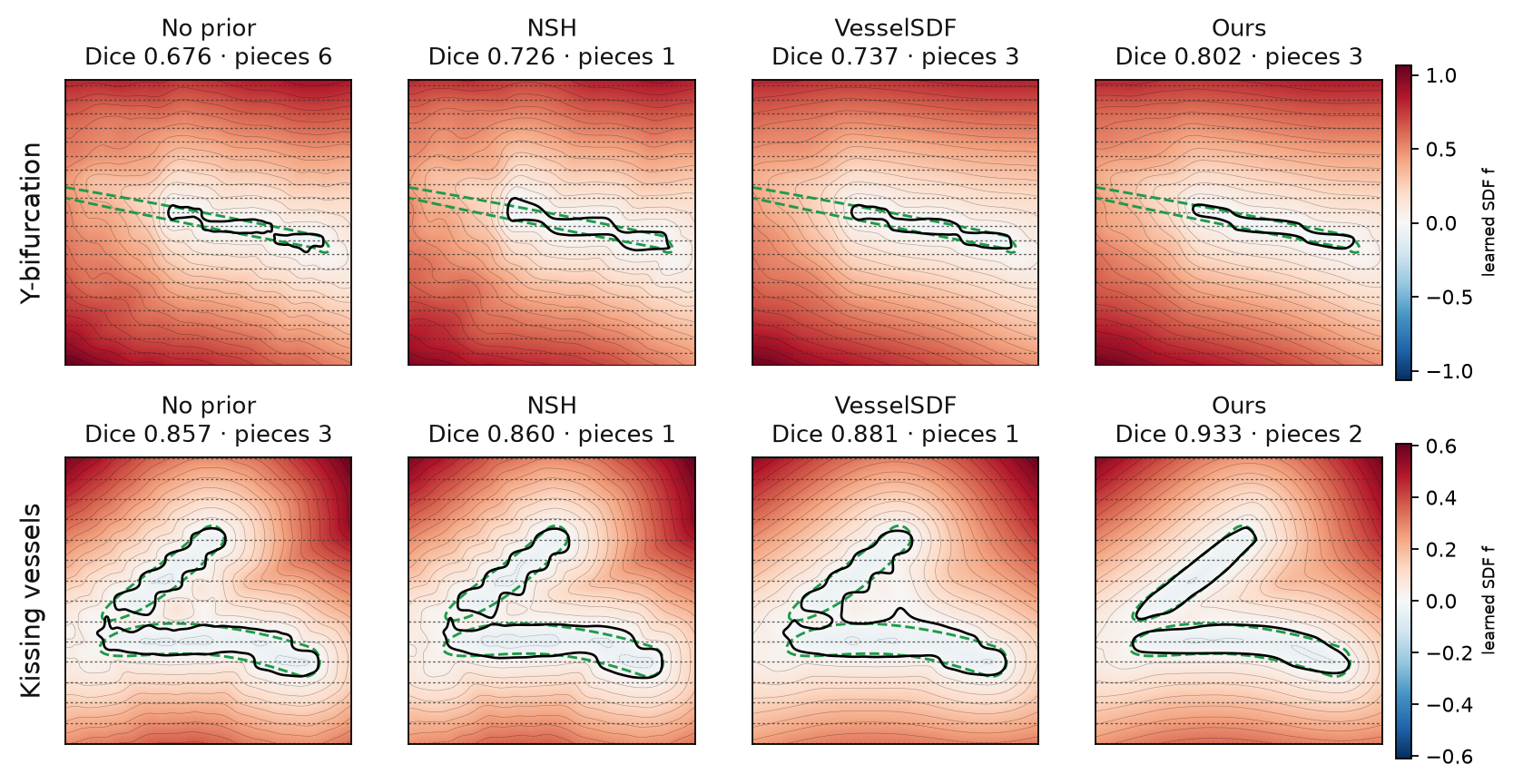}
\caption{\textbf{Learned SDF cross-sections at $k=4$} on a Y-bifurcation (top) and parallel kissing vessels (bottom). Without a prior, the zero level set changes sharply between observed slices. NSH and VesselSDF reduce some artifacts but distort the cross-section or connect nearby vessels, whereas our prior preserves the intended geometry. Dotted lines mark observed slices, and dashed green curves denote ground truth.}
\label{fig:ref_toy_field}
\end{figure*}

\begin{figure*}[t]
\centering
\includegraphics[width=\textwidth,height=0.82\textheight,keepaspectratio]{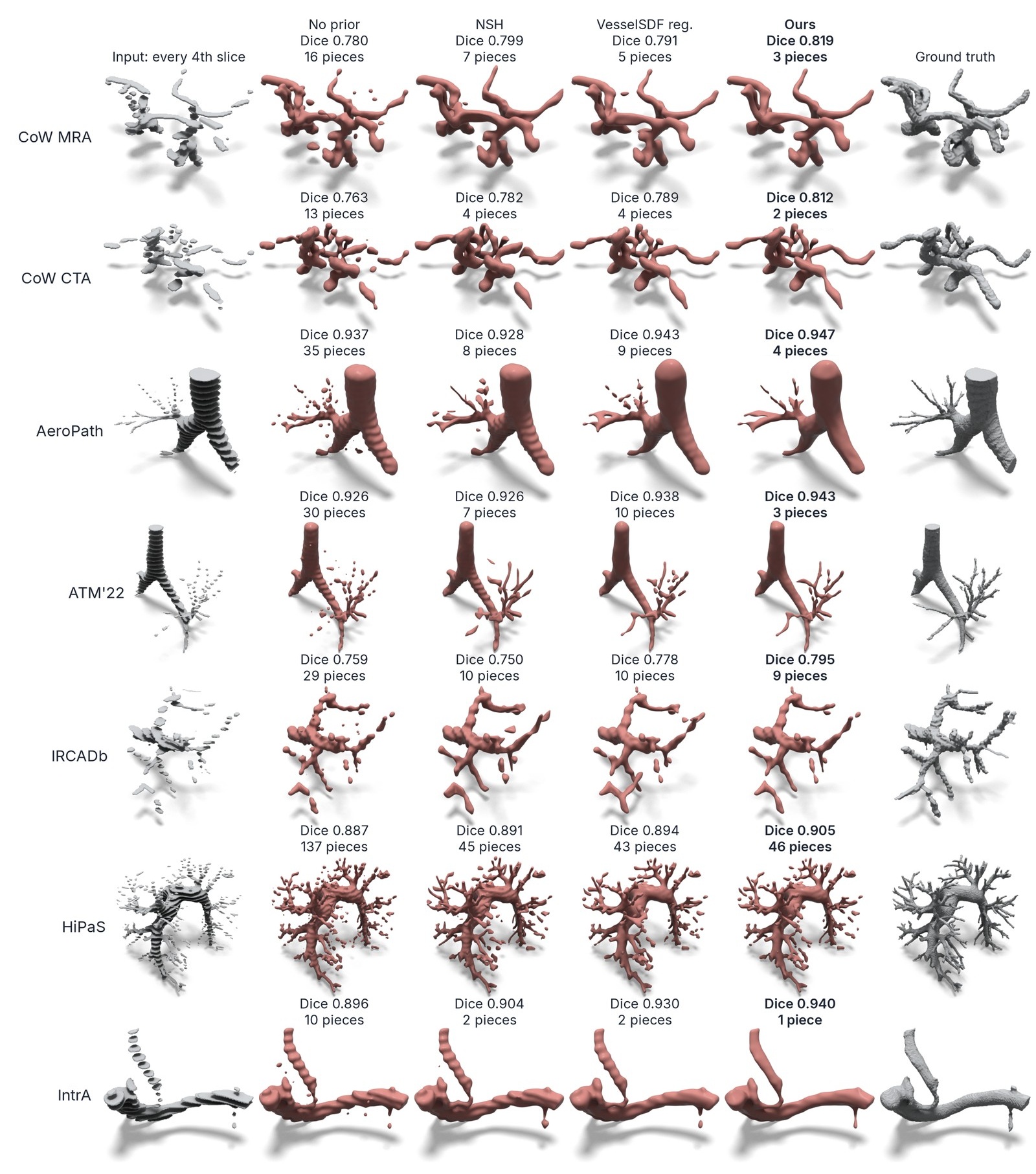}
\caption{\textbf{Qualitative reconstruction on seven real datasets at $k=4$.} Columns show the observed slices, reconstructions without a prior, NSH, VesselSDF regularization, ours, and the ground truth. Dice and the number of connected pieces are reported for each reconstruction.}
\label{fig:recon-real}
\end{figure*}

Topology metric such as connected-component error $|\Delta\beta_0|$ provides complementary yet insufficient information on reconstruction performance (\cref{tab:recon-full}).
NSH~\cite{wang2023nsh} combined with VesselSDF~\cite{vesselsdf2025} attains a lower $|\Delta\beta_0|$ on several datasets despite lower Dice and clDice, which does not indicate faithfully reconstruction of GT vessels, as shown in~\cref{fig:recon-real,fig:recon-synthetic}.
These methods either dilate the vessel radii and merge with nearby floaters, thereby reducing the number of connected components or show banding in the missing regions~\cref{fig:recon-real}.
Moreover, a count of connected components fails to distinguish an ``accurate'' connectivity from a false bridge \ie, merging nearby vessels, which can reduce $|\Delta\beta_0|$ while degrading the reconstructed geometry.
The field visualizations in \cref{fig:ref_toy_field} illustrate this specific failure.

We observe similar behaviour for sparse reconstruction of synthetic geometrical objects~\cref{fig:recon-synthetic}: a thin Y-bifurcation, helix, kissing tubes, tapering octopus, and procedural arterial trees.
Under sparse observation, our full prior achieves the highest Dice on all five kinds of shapes.
Removing either the tube loss or the off-surface regularizer degrades reconstruction on branching and tortuous shapes.
\label{sec:supp-synthetic}

\begin{table*}[h]\centering\scriptsize\setlength{\tabcolsep}{1.8pt}
\begin{threeparttable}
\begin{adjustbox}{max width=\textwidth}
\begin{tabular}{lccccccccccccccc}
\toprule
 & \multicolumn{3}{c}{Thin Y} & \multicolumn{3}{c}{Coil} & \multicolumn{3}{c}{Kissing tubes} & \multicolumn{3}{c}{Octopus} & \multicolumn{3}{c}{Vessel trees}\\
Method & Dice$\uparrow$ & clDice$\uparrow$ & $|\Delta\beta_0|\downarrow$ & Dice$\uparrow$ & clDice$\uparrow$ & $|\Delta\beta_0|\downarrow$ & Dice$\uparrow$ & clDice$\uparrow$ & $|\Delta\beta_0|\downarrow$ & Dice$\uparrow$ & clDice$\uparrow$ & $|\Delta\beta_0|\downarrow$ & Dice$\uparrow$ & clDice$\uparrow$ & $|\Delta\beta_0|\downarrow$\\
\midrule
\multicolumn{16}{l}{\textit{Every 4th slice ($k=4$)}}\\
No prior & 0.696\std{.063} & 0.852\std{.074} & 5.1\std{2.6} & 0.690\std{.108} & 0.805\std{.159} & 5.8\std{4.7} & 0.797\std{.052} & 0.955\std{.040} & 1.6\std{.9} & 0.920\std{.009} & 0.980\std{.013} & 7.9\std{4.1} & 0.743\std{.039} & 0.803\std{.053} & 10.1\std{3.8}\\
NSH~\cite{wang2023nsh} & 0.759\std{.038} & \cellcolor{tabsecond}0.968\std{.028} & 0.6\std{1.1} & 0.740\std{.094} & \cellcolor{tabsecond}0.867\std{.104} & 0.9\std{1.4} & 0.820\std{.031} & 0.974\std{.032} & \cellcolor{tabsecond}0.4\std{.5} & 0.937\std{.008} & \cellcolor{tabfirst}0.998\std{.003} & \cellcolor{tabsecond}0.6\std{1.4} & 0.730\std{.060} & \cellcolor{tabsecond}0.821\std{.070} & 2.9\std{1.4}\\
VesselSDF reg.~\cite{vesselsdf2025} & 0.748\std{.054} & 0.931\std{.057} & 1.8\std{2.3} & 0.687\std{.134} & 0.788\std{.192} & 1.0\std{1.6} & 0.827\std{.045} & 0.977\std{.033} & 0.6\std{.5} & 0.952\std{.005} & 0.996\std{.007} & \cellcolor{tabfirst}0.0\std{.0} & \cellcolor{tabsecond}0.763\std{.058} & 0.815\std{.082} & 2.0\std{1.3}\\
(NSH + VesselSDF) & \cellcolor{tabsecond}0.802\std{.031} & \cellcolor{tabfirst}0.985\std{.011} & \cellcolor{tabfirst}0.0\std{.0} & \cellcolor{tabsecond}0.751\std{.110} & 0.865\std{.103} & \cellcolor{tabfirst}0.0\std{.0} & \cellcolor{tabsecond}0.850\std{.031} & \cellcolor{tabsecond}0.978\std{.031} & 0.5\std{.5} & \cellcolor{tabsecond}0.957\std{.006} & 0.994\std{.008} & \cellcolor{tabfirst}0.0\std{.0} & 0.755\std{.071} & 0.794\std{.097} & \cellcolor{tabfirst}0.9\std{.8}\\
Ours & \cellcolor{tabfirst}0.840\std{.064} & \cellcolor{tabfirst}0.985\std{.019} & \cellcolor{tabsecond}0.5\std{.8} & \cellcolor{tabfirst}0.793\std{.115} & \cellcolor{tabfirst}0.900\std{.098} & \cellcolor{tabsecond}0.2\std{.5} & \cellcolor{tabfirst}0.884\std{.036} & \cellcolor{tabfirst}0.985\std{.030} & \cellcolor{tabfirst}0.0\std{.0} & \cellcolor{tabfirst}0.959\std{.005} & \cellcolor{tabsecond}0.997\std{.006} & \cellcolor{tabfirst}0.0\std{.0} & \cellcolor{tabfirst}0.788\std{.066} & \cellcolor{tabfirst}0.844\std{.089} & \cellcolor{tabsecond}1.4\std{.7}\\
\midrule
\multicolumn{16}{l}{\textit{Component ablations at $k=4$}}\\
Ours w/o tube score & \cellcolor{tabsecond}0.777\std{.071} & \cellcolor{tabsecond}0.926\std{.064} & \cellcolor{tabsecond}0.8\std{.7} & 0.729\std{.158} & 0.851\std{.145} & 1.4\std{1.7} & 0.869\std{.049} & \cellcolor{tabsecond}0.966\std{.033} & 0.4\std{.5} & 0.960\std{.008} & \cellcolor{tabsecond}0.998\std{.002} & \cellcolor{tabfirst}0.0\std{.0} & \cellcolor{tabsecond}0.827\std{.059} & \cellcolor{tabsecond}0.833\std{.074} & \cellcolor{tabsecond}2.2\std{1.5}\\
Ours w/o off-surface ($\mathcal L_\text{VS}$) & 0.750\std{.122} & 0.825\std{.091} & 1.9\std{1.1} & \cellcolor{tabsecond}0.778\std{.148} & \cellcolor{tabsecond}0.857\std{.145} & \cellcolor{tabsecond}1.0\std{1.3} & \cellcolor{tabsecond}0.883\std{.032} & 0.919\std{.041} & \cellcolor{tabsecond}0.1\std{.4} & \cellcolor{tabsecond}0.964\std{.006} & 0.984\std{.015} & 1.4\std{2.0} & 0.802\std{.061} & 0.773\std{.083} & 3.1\std{1.7}\\
Ours w/o anti-sheet & \cellcolor{tabfirst}0.822\std{.096} & \cellcolor{tabfirst}0.949\std{.059} & \cellcolor{tabfirst}0.6\std{.7} & \cellcolor{tabfirst}0.795\std{.133} & \cellcolor{tabfirst}0.880\std{.136} & \cellcolor{tabfirst}0.6\std{1.2} & \cellcolor{tabfirst}0.907\std{.027} & \cellcolor{tabfirst}0.982\std{.027} & \cellcolor{tabfirst}0.0\std{.0} & \cellcolor{tabfirst}0.966\std{.007} & \cellcolor{tabfirst}0.999\std{.001} & \cellcolor{tabfirst}0.0\std{.0} & \cellcolor{tabfirst}0.833\std{.049} & \cellcolor{tabfirst}0.835\std{.076} & \cellcolor{tabfirst}1.8\std{.9}\\
\midrule
\multicolumn{16}{l}{\textit{Complete segmentation ($k=1$)}}\\
No prior & \cellcolor{tabfirst}0.999\std{.001} & \cellcolor{tabsecond}0.999\std{.002} & 0.4\std{.7} & \cellcolor{tabfirst}0.995\std{.005} & 0.994\std{.012} & 0.9\std{1.5} & \cellcolor{tabfirst}0.999\std{.001} & 0.996\std{.008} & 0.8\std{.9} & \cellcolor{tabfirst}0.998\std{.001} & 0.995\std{.004} & 3.4\std{2.9} & \cellcolor{tabfirst}0.996\std{.003} & \cellcolor{tabfirst}0.977\std{.037} & 1.6\std{1.1}\\
NSH~\cite{wang2023nsh} & 0.990\std{.005} & 0.998\std{.003} & \cellcolor{tabfirst}0.0\std{.0} & 0.976\std{.023} & 0.994\std{.010} & \cellcolor{tabfirst}0.0\std{.0} & \cellcolor{tabsecond}0.997\std{.002} & \cellcolor{tabfirst}0.999\std{.002} & \cellcolor{tabfirst}0.0\std{.0} & \cellcolor{tabsecond}0.997\std{.001} & \cellcolor{tabfirst}1.000\std{.001} & \cellcolor{tabsecond}0.2\std{.5} & 0.976\std{.009} & 0.965\std{.028} & 0.4\std{.5}\\
VesselSDF reg.~\cite{vesselsdf2025} & 0.991\std{.004} & \cellcolor{tabfirst}1.000\std{.000} & \cellcolor{tabfirst}0.0\std{.0} & \cellcolor{tabsecond}0.984\std{.006} & \cellcolor{tabsecond}0.996\std{.009} & \cellcolor{tabsecond}0.1\std{.4} & 0.992\std{.002} & \cellcolor{tabfirst}0.999\std{.002} & \cellcolor{tabfirst}0.0\std{.0} & 0.993\std{.002} & \cellcolor{tabsecond}0.999\std{.002} & \cellcolor{tabfirst}0.1\std{.4} & \cellcolor{tabsecond}0.977\std{.007} & \cellcolor{tabsecond}0.972\std{.038} & \cellcolor{tabsecond}0.1\std{.4}\\
(NSH + VesselSDF) & 0.984\std{.004} & \cellcolor{tabsecond}0.999\std{.002} & \cellcolor{tabfirst}0.0\std{.0} & 0.956\std{.030} & 0.989\std{.016} & \cellcolor{tabfirst}0.0\std{.0} & 0.989\std{.006} & \cellcolor{tabfirst}0.999\std{.002} & \cellcolor{tabfirst}0.0\std{.0} & 0.991\std{.002} & \cellcolor{tabsecond}0.999\std{.002} & \cellcolor{tabfirst}0.1\std{.4} & 0.955\std{.010} & 0.957\std{.035} & \cellcolor{tabfirst}0.0\std{.0}\\
Ours & \cellcolor{tabsecond}0.992\std{.004} & \cellcolor{tabfirst}1.000\std{.000} & \cellcolor{tabfirst}0.0\std{.0} & \cellcolor{tabsecond}0.984\std{.008} & \cellcolor{tabfirst}0.997\std{.005} & \cellcolor{tabsecond}0.1\std{.4} & 0.993\std{.002} & \cellcolor{tabfirst}0.999\std{.002} & \cellcolor{tabfirst}0.0\std{.0} & 0.993\std{.002} & \cellcolor{tabsecond}0.999\std{.002} & \cellcolor{tabfirst}0.1\std{.4} & 0.976\std{.007} & 0.970\std{.038} & \cellcolor{tabsecond}0.1\std{.4}\\
\bottomrule
\end{tabular}

\end{adjustbox}
\caption{\textbf{Reconstruction and component ablations on the five synthetic vascular families} reported as mean over 3 random seeds.
\colorbox{tabfirst}{best} and \colorbox{tabsecond}{second-best} result per column.}
\label{tab:synth}
\end{threeparttable}
\end{table*}

\subsection{Surface quality}
\label{sec:supp-surface}
Since 
Dice and clDice do not measure the jagged surfaces or vessel radii visible in the reconstructions,
we quantify the quality of surface using smoothness, radius error, and spurious volume,
and report the results in~\cref{tab:supp-surface}.
We explain each measure next.

\paragraph{Smoothness.}
We extract each zero level set with marching cubes at $192^3$ and apply 10 iterations of Taubin smoothing~\cite{taubin1995curve} with $\lambda=0.5$ and $\mu=-0.53$. 
We define roughness $R$ as the root-mean-square vertex displacement along the original surface normals, measured in voxels at $192^3$. 
The smoothness score is $100(1-R/R_\mathrm{ref})$, where $R_\mathrm{ref}=0.047$ is the displacement of a tube with $\pm1$-voxel ripples. 
A perfectly smooth surface has a score of $100$; higher is better.

\paragraph{Radius error.}
At each point on the GT centerline, we estimate the predicted radius by casting a ray to the reconstructed surface.
The signed relative error $\Delta r/r$ measures bias: negative values indicate thinning and positive values indicate inflation.
However, these methods may increase or decrease the vessel radii in various branch locations, and since the errors in opposite directions would cancel out, we report $|\Delta r|$ in voxels as the radius-accuracy measure.
Note that the signed bias $\Delta r/r$ and absolute error $|\Delta r|$ measure different properties. 
NSH has an average bias closer to zero ($-1\%$), but has larger absolute error ($0.45$ voxels) which indicates that local overestimation and underestimation of radii cancels in the average, as visible in the reconstructed samples in~\cref{fig:recon-real}.
Ours retains a directional thinning bias ($-11\%$), however, its lower absolute error ($0.42$ voxels, $7\%$ below NSH) means that the estimated radii are closer to the GT overall.
Relative to no prior ($-19\%$), ours also reduces the thinning induced by sparse observations.

\paragraph{Spurious volume.}
We measure predicted volume more than one voxel outside the ground-truth vessel and report it as a percentage of the GT vessel volume.

\begin{table}[t]
\centering
\scriptsize
\begin{adjustbox}{max width=\linewidth}
\begin{tabular}{lcccc}
\toprule
Method & Smooth.$\uparrow$ & Spur.\,vol.$\downarrow$ & $|\Delta r|\downarrow$ & $\Delta r/r$\\
\midrule
\multicolumn{5}{l}{\textit{Dense ($k=1$)}}\\
No prior & \textbf{70.6} & 1.8 & \textbf{0.12} & $+9\%$\\
Ours & 70.6 & \textbf{1.8} & 0.12 & \textbf{$+9\%$}\\
\midrule
\multicolumn{5}{l}{\textit{Sparse ($k=4$)}}\\
No prior & 67.9 & 3.7 & 0.46 & $-19\%$\\
NSH~\cite{wang2023nsh} & 71.6 & 7.0 & 0.45 & \textbf{$-1\%$}\\
VesselSDF reg.~\cite{vesselsdf2025} & \textbf{75.4} & 5.2 & 0.47 & $-9\%$\\
(NSH + VesselSDF) & 76.4 & 7.5 & 0.47 & $-2\%$\\
Ours & 74.5 & \textbf{3.0} & \textbf{0.42} & $-11\%$\\
\bottomrule
\end{tabular}

\end{adjustbox}
\caption{\textbf{Average surface quality under dense ($k=1$) and sparse ($k=4$) supervision.} Definitions are given in \cref{sec:supp-surface}.}
\label{tab:supp-surface}
\end{table}

\begin{table*}[t]
\centering
\scriptsize
\begin{adjustbox}{max width=\textwidth}
\begin{tabular}{lcccccccc}
\toprule
& \multicolumn{2}{c}{CoW MRA}
& \multicolumn{2}{c}{CoW CTA}
& \multicolumn{2}{c}{AeroPath}
& \multicolumn{2}{c}{IntrA}\\
\cmidrule(lr){2-3}\cmidrule(lr){4-5}\cmidrule(lr){6-7}\cmidrule(lr){8-9}
Method
& Rough.$\downarrow$ & Spur.\,vol.$\downarrow$
& Rough.$\downarrow$ & Spur.\,vol.$\downarrow$
& Rough.$\downarrow$ & Spur.\,vol.$\downarrow$
& Rough.$\downarrow$ & Spur.\,vol.$\downarrow$\\
\midrule
No prior
& 16.6 & 5.2
& 16.5 & 5.2
& 15.5 & 5.0
& 10.1 & 1.2\\
NSH~\cite{wang2023nsh}
& 14.9 & 8.8
& 14.5 & 12.0
& 13.9 & 9.1
& 8.7 & 1.2\\
VesselSDF reg.~\cite{vesselsdf2025}
& 13.2 & 6.6
& 13.4 & 5.9
& 12.0 & 8.7
& 6.5 & 0.4\\
Ours
& 13.6 & 2.5
& 13.6 & 2.6
& 12.2 & 5.9
& 6.7 & 0.7\\
\bottomrule
\end{tabular}

\end{adjustbox}
\caption{\textbf{Per-dataset surface quality under sparse supervision ($k=4$)}, averaged over 3 seeds. Roughness is the RMS normal displacement under Taubin smoothing ($\times10^{-3}$ voxels); spurious volume is reported as a percentage of the ground-truth vessel volume.}
\label{tab:supp-surface-dataset}
\end{table*}

\subsection{Tube-energy localization}
\begin{figure}[!t]
\centering
\includegraphics[width=\linewidth]{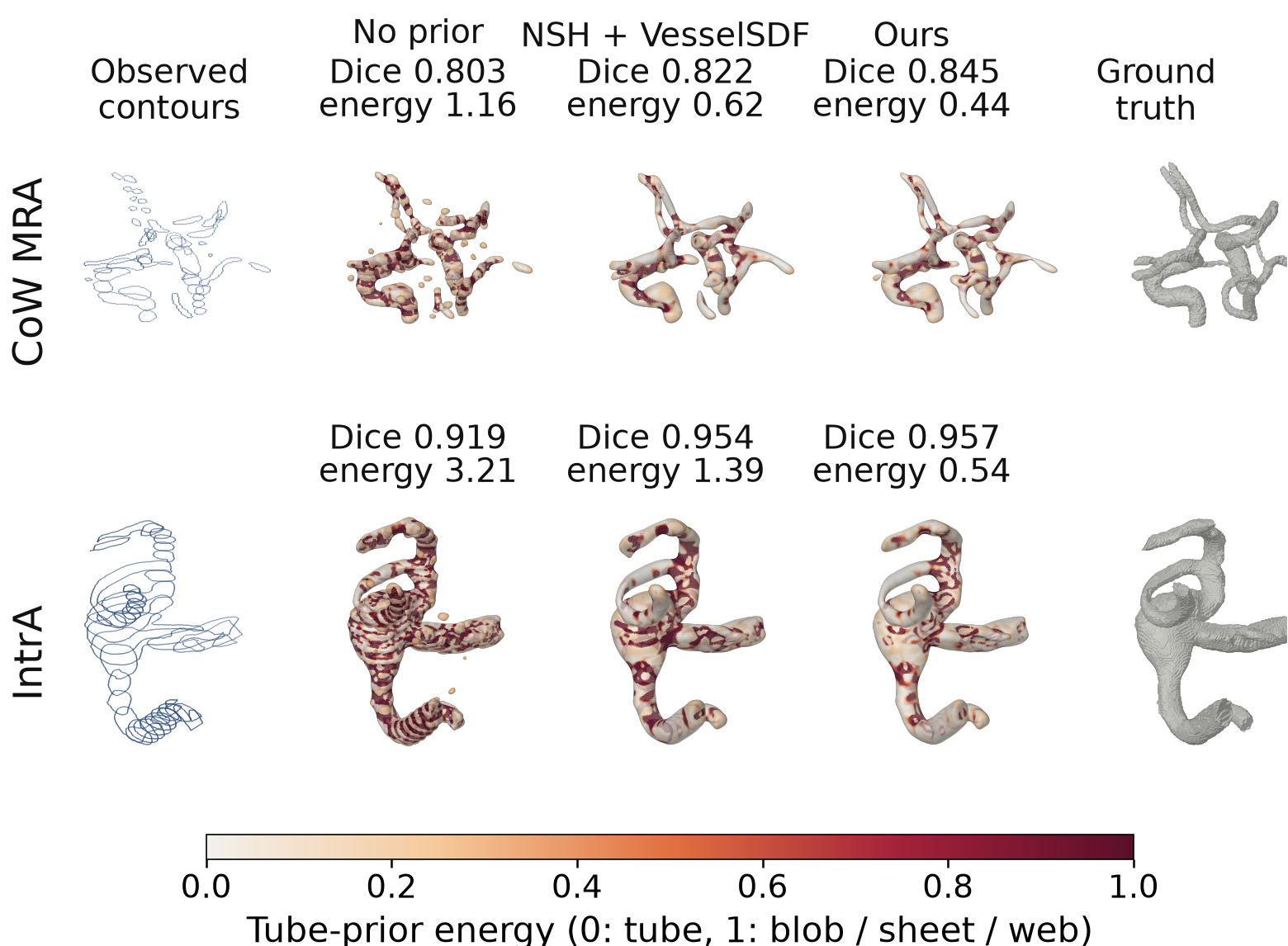}
\caption{\textbf{Tube-prior energy $e_\text{tube}$ on sparse reconstructions ($k=4$)} for CoW MRA~\cite{yang2023topcow} and IntrA~\cite{yang2020intra}. High energy in baseline reconstructions localizes slice banding, floaters, and inter-vessel webs.}
\label{fig:energy}
\end{figure}

Due to the formulation of our Hessian-based tube prior, we expect to observe lower energy for the reconstructions~\cref{fig:energy}.
For baseline regularizers, we notice
high-energy regions which coincides with visible slice banding, disconnected floaters, and inter-vessel webs, while regular vessel segments remain low-energy.
Thus,~\cref{fig:energy} shows that the proposed energy term is responsive to the geometric defects targeted by the prior 
irrespective of 
the vessel radius.

\section{Sensitivity to slice spacing}
\begin{table}[h]\centering\scriptsize\setlength{\tabcolsep}{2pt}
\begin{threeparttable}
\begin{adjustbox}{max width=\linewidth}
\begin{tabular}{lccccc}
\toprule
Method & $k=2$ & $k=4$ & $k=8$ & $k=16$ & full\\
\midrule
No prior & \cellcolor{tabsecond}0.951\std{0.027} & 0.858\std{0.075} & \cellcolor{tabsecond}0.683\std{0.149} & 0.392\std{0.148} & \cellcolor{tabfirst}0.981\std{0.013}\\
NSH~\cite{wang2023nsh} & \cellcolor{tabfirst}0.954\std{0.024} & 0.859\std{0.072} & 0.679\std{0.147} & 0.400\std{0.148} & \cellcolor{tabsecond}0.975\std{0.015}\\
VesselSDF reg.~\cite{vesselsdf2025} & 0.950\std{0.025} & \cellcolor{tabsecond}0.870\std{0.072} & 0.674\std{0.167} & \cellcolor{tabsecond}0.423\std{0.163} & 0.949\std{0.043}\\
(NSH~\cite{wang2023nsh} + VesselSDF) & 0.948\std{0.026} & 0.868\std{0.072} & 0.663\std{0.168} & 0.416\std{0.163} & 0.942\std{0.046}\\
Ours & \cellcolor{tabfirst}0.954\std{0.023} & \cellcolor{tabfirst}0.884\std{0.065} & \cellcolor{tabfirst}0.709\std{0.153} & \cellcolor{tabfirst}0.424\std{0.160} & \cellcolor{tabfirst}0.981\std{0.012}\\
\midrule
Ours $-$ no prior & +0.004\std{0.008} & +0.026\std{0.017} & +0.026\std{0.030} & +0.032\std{0.039} & +0.000\std{0.001}\\
\bottomrule
\end{tabular}

\end{adjustbox}
\caption{\textbf{Native Dice across slice spacings $k$} reported as mean across seven real datasets. \colorbox{tabfirst}{best} and \colorbox{tabsecond}{second-best} result per column.}
\label{tab:k-ablation}
\end{threeparttable}
\end{table}

\begin{table}[h]\centering\scriptsize\setlength{\tabcolsep}{2pt}
\begin{threeparttable}
\begin{adjustbox}{max width=\textwidth}
\begin{tabular}{llccccc}
\toprule
Dataset & Method & $k=2$ & $k=4$ & $k=8$ & $k=16$ & full\\
\midrule
CoW MRA & No prior & 0.944\std{0.009} & 0.777\std{0.034} & \cellcolor{tabsecond}0.508\std{0.081} & 0.220\std{0.057} & \cellcolor{tabsecond}0.981\std{0.006}\\
 & NSH & \cellcolor{tabsecond}0.951\std{0.009} & 0.789\std{0.041} & 0.506\std{0.082} & \cellcolor{tabsecond}0.229\std{0.061} & 0.973\std{0.010}\\
 & VesselSDF reg. & 0.950\std{0.009} & 0.797\std{0.041} & 0.485\std{0.083} & 0.218\std{0.044} & 0.954\std{0.040}\\
 & (NSH + VesselSDF) & 0.945\std{0.010} & \cellcolor{tabsecond}0.800\std{0.046} & 0.471\std{0.085} & 0.212\std{0.043} & 0.953\std{0.031}\\
 & Ours & \cellcolor{tabfirst}0.952\std{0.009} & \cellcolor{tabfirst}0.824\std{0.033} & \cellcolor{tabfirst}0.535\std{0.073} & \cellcolor{tabfirst}0.234\std{0.055} & \cellcolor{tabfirst}0.982\std{0.006}\\
\midrule
CoW CTA & No prior & 0.910\std{0.015} & 0.739\std{0.053} & 0.457\std{0.074} & 0.206\std{0.043} & \cellcolor{tabfirst}0.981\std{0.006}\\
 & NSH & 0.926\std{0.013} & 0.747\std{0.054} & \cellcolor{tabsecond}0.474\std{0.078} & 0.222\std{0.036} & \cellcolor{tabsecond}0.973\std{0.009}\\
 & VesselSDF reg. & \cellcolor{tabfirst}0.931\std{0.012} & 0.767\std{0.056} & 0.429\std{0.085} & \cellcolor{tabsecond}0.239\std{0.047} & 0.961\std{0.030}\\
 & (NSH + VesselSDF) & 0.927\std{0.014} & \cellcolor{tabsecond}0.771\std{0.068} & 0.432\std{0.093} & \cellcolor{tabsecond}0.239\std{0.043} & 0.959\std{0.025}\\
 & Ours & \cellcolor{tabsecond}0.930\std{0.012} & \cellcolor{tabfirst}0.786\std{0.053} & \cellcolor{tabfirst}0.486\std{0.104} & \cellcolor{tabfirst}0.243\std{0.040} & \cellcolor{tabfirst}0.981\std{0.005}\\
\midrule
AeroPath & No prior & \cellcolor{tabsecond}0.970\std{0.010} & 0.917\std{0.027} & 0.779\std{0.078} & 0.489\std{0.137} & \cellcolor{tabfirst}0.989\std{0.003}\\
 & NSH & \cellcolor{tabfirst}0.971\std{0.010} & 0.911\std{0.034} & 0.767\std{0.090} & 0.493\std{0.141} & \cellcolor{tabsecond}0.984\std{0.006}\\
 & VesselSDF reg. & 0.968\std{0.010} & \cellcolor{tabsecond}0.924\std{0.030} & \cellcolor{tabsecond}0.785\std{0.087} & \cellcolor{tabfirst}0.552\std{0.145} & 0.970\std{0.018}\\
 & (NSH + VesselSDF) & 0.966\std{0.011} & 0.915\std{0.036} & 0.767\std{0.096} & 0.538\std{0.150} & 0.955\std{0.032}\\
 & Ours & 0.969\std{0.009} & \cellcolor{tabfirst}0.934\std{0.023} & \cellcolor{tabfirst}0.810\std{0.077} & \cellcolor{tabsecond}0.547\std{0.163} & \cellcolor{tabfirst}0.989\std{0.003}\\
\midrule
ATM'22 & No prior & \cellcolor{tabsecond}0.963\std{0.011} & \cellcolor{tabsecond}0.905\std{0.029} & \cellcolor{tabsecond}0.770\std{0.072} & 0.409\std{0.043} & \cellcolor{tabfirst}0.987\std{0.003}\\
 & NSH & \cellcolor{tabfirst}0.964\std{0.011} & 0.896\std{0.036} & 0.756\std{0.085} & 0.427\std{0.051} & \cellcolor{tabsecond}0.981\std{0.006}\\
 & VesselSDF reg. & 0.960\std{0.013} & \cellcolor{tabsecond}0.905\std{0.036} & 0.756\std{0.084} & \cellcolor{tabsecond}0.467\std{0.058} & 0.971\std{0.013}\\
 & (NSH + VesselSDF) & 0.957\std{0.013} & 0.893\std{0.042} & 0.739\std{0.090} & 0.456\std{0.058} & 0.958\std{0.024}\\
 & Ours & \cellcolor{tabsecond}0.963\std{0.010} & \cellcolor{tabfirst}0.919\std{0.029} & \cellcolor{tabfirst}0.797\std{0.080} & \cellcolor{tabfirst}0.469\std{0.049} & \cellcolor{tabfirst}0.987\std{0.004}\\
\midrule
IntrA & No prior & 0.978\std{0.006} & 0.923\std{0.021} & 0.832\std{0.049} & 0.558\std{0.109} & \cellcolor{tabfirst}0.993\std{0.002}\\
 & NSH & \cellcolor{tabsecond}0.980\std{0.005} & 0.930\std{0.020} & 0.843\std{0.049} & 0.576\std{0.107} & \cellcolor{tabfirst}0.993\std{0.002}\\
 & VesselSDF reg. & \cellcolor{tabfirst}0.983\std{0.005} & 0.954\std{0.015} & 0.867\std{0.043} & \cellcolor{tabsecond}0.617\std{0.121} & \cellcolor{tabsecond}0.991\std{0.003}\\
 & (NSH + VesselSDF) & \cellcolor{tabfirst}0.983\std{0.005} & \cellcolor{tabsecond}0.956\std{0.014} & \cellcolor{tabsecond}0.873\std{0.044} & \cellcolor{tabfirst}0.623\std{0.120} & 0.990\std{0.003}\\
 & Ours & \cellcolor{tabfirst}0.983\std{0.005} & \cellcolor{tabfirst}0.958\std{0.013} & \cellcolor{tabfirst}0.876\std{0.039} & 0.608\std{0.125} & \cellcolor{tabfirst}0.993\std{0.002}\\
\midrule
IRCADb & No prior & \cellcolor{tabfirst}0.926\std{0.030} & 0.862\std{0.049} & \cellcolor{tabsecond}0.704\std{0.081} & 0.417\std{0.115} & \cellcolor{tabfirst}0.957\std{0.011}\\
 & NSH & \cellcolor{tabsecond}0.923\std{0.029} & 0.863\std{0.051} & 0.698\std{0.091} & \cellcolor{tabsecond}0.422\std{0.119} & \cellcolor{tabsecond}0.948\std{0.013}\\
 & VesselSDF reg. & 0.913\std{0.024} & \cellcolor{tabsecond}0.865\std{0.041} & 0.684\std{0.098} & 0.420\std{0.115} & 0.905\std{0.040}\\
 & (NSH + VesselSDF) & 0.909\std{0.026} & 0.862\std{0.043} & 0.671\std{0.103} & 0.416\std{0.110} & 0.898\std{0.041}\\
 & Ours & \cellcolor{tabsecond}0.923\std{0.026} & \cellcolor{tabfirst}0.873\std{0.039} & \cellcolor{tabfirst}0.725\std{0.082} & \cellcolor{tabfirst}0.424\std{0.110} & \cellcolor{tabfirst}0.957\std{0.012}\\
\midrule
HiPaS & No prior & \cellcolor{tabfirst}0.963\std{0.006} & 0.879\std{0.019} & \cellcolor{tabsecond}0.733\std{0.026} & \cellcolor{tabsecond}0.447\std{0.029} & \cellcolor{tabsecond}0.976\std{0.004}\\
 & NSH & \cellcolor{tabsecond}0.962\std{0.005} & 0.880\std{0.019} & 0.711\std{0.030} & 0.432\std{0.036} & 0.971\std{0.005}\\
 & VesselSDF reg. & 0.947\std{0.008} & \cellcolor{tabsecond}0.882\std{0.023} & 0.712\std{0.048} & \cellcolor{tabfirst}0.448\std{0.047} & 0.891\std{0.028}\\
 & (NSH + VesselSDF) & 0.944\std{0.009} & 0.879\std{0.024} & 0.691\std{0.049} & 0.430\std{0.045} & 0.879\std{0.032}\\
 & Ours & 0.960\std{0.006} & \cellcolor{tabfirst}0.893\std{0.020} & \cellcolor{tabfirst}0.735\std{0.044} & 0.442\std{0.042} & \cellcolor{tabfirst}0.977\std{0.004}\\
\bottomrule
\end{tabular}

\end{adjustbox}
\caption{\textbf{Per-dataset native Dice across slice spacings $k$} (mean over 8 test cases per dataset). \colorbox{tabfirst}{best} and \colorbox{tabsecond}{second-best} result per dataset and column.}
\label{tab:k-ablation-dataset}
\end{threeparttable}
\end{table}

\Cref{tab:k-ablation} averages performance across the seven real datasets, while \cref{tab:k-ablation-dataset} reports performance on each dataset separately. 
Our method improves mean Dice over ``no prior'' at every sparsity and matches it under dense observation.
The absolute gains persists at $k=16$, but the variance increases because entire branches can fall between widely separated slices.
At this extreme spacing, our method retains the highest overall mean.

\begin{table}[h]
\centering
\scriptsize
\begin{tabular}{lll}\toprule
Component & Parameter & Value \\\midrule
SDF network & MLP depth $\times$ width & $4\times 256$ \\
 & Activation & Softplus, $\beta=100$ \\
 & Positional encoding & Fourier features, $\sigma=2$ \\
Optimization & Optimizer & Adam (float32) \\
 & Learning rate & $10^{-4}$ \\
 & Iterations & 3{,}000 \\
 & Batch size & 16{,}384 points \\
Data \& Eikonal & Occupancy sharpness $\tau$ & 0.25 voxel \\
 & Contour $\lambda_n$ & $0.1$ \\
 & Eikonal $\lambda_\text{eik}$ & $1.0$ \\
 & Complete-data band & 3 voxels \\
Tube prior & Huber threshold $\delta$ & $0.5$ \\
 & Anti-sheet $\lambda_\text{sh}$ & $0.3$ \\
 & Stabilizer $c_\varepsilon$ & $0.01$ \\
 & Junction factor $w_\text{sad}$ & $\{0.5, 1.0\}$ \\
Spatial mod. & Length scale $\sigma_g$ & $1$ voxel \\
Off-surface & Decay $\beta$ & $100$ \\
 & Threshold $d_\text{far}$ & $0.1$ \\
 & Band $\sigma_s$ & $0.05$ \\
 & Step $\delta_\xi$ & $0.01$ \\
Calibration & Synthetic $\lambda_\text{tube}$ & $0.309$ \\
 & Synthetic $\lambda_\text{VS}$ & $0.00316$ \\
 & Real $\lambda_\text{tube}$ & $0.0483$ \\
 & Real $\lambda_\text{VS}$ & $0.00222$ \\
 & NSH $\lambda_\text{NSH}$ & $1.5\times 10^{-5}$ \\\bottomrule
\end{tabular}

\caption{\textbf{Fixed architecture, optimization, and loss hyperparameters.}}
\label{tab:hyperparams}
\end{table}

\section{Implementation details}
\subsection{Hyperparameters and coefficient selection}
\label{sec:suppl-hyperparams}
\Cref{tab:hyperparams} lists all hyperparameters of the neural SDF architecture, and the loss terms: data supervision, tube prior, spatial modulation, and off-surface regularizer.

\section{Generation details}
\begin{figure*}[t]
\centering
\includegraphics[width=\linewidth]{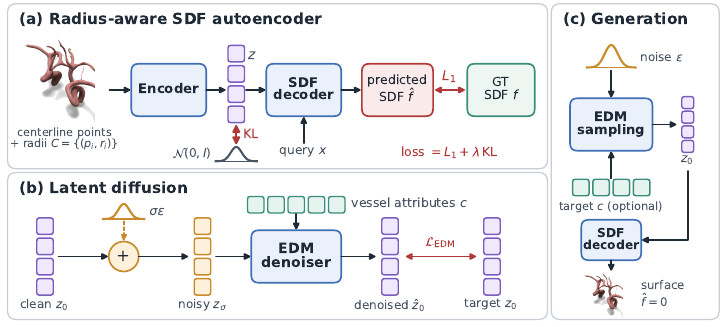}
\caption{\textbf{Radius-aware latent SDF generation pipeline.} (a) A centerline-and-radius encoder maps each vessel to latent tokens, and an SDF decoder reconstructs its surface. (b) An attribute-conditioned EDM models the latent distribution. (c) The trained model supports unconditional sampling and attribute-guided synthesis.}
\label{fig:gen-pipeline}
\end{figure*}

\paragraph{Baseline selection.}
We use two types of baselines for evaluating generation. 
TrIND~\cite{sinha2024trind} is the closest method to ours that uses implicit fields for generation. 
VesselVAE~\cite{feldman2023vesselvae} and VesselGPT~\cite{vesselgpt2025} represent vessels explicitly using recursive variational and autoregressive models. 
We evaluate these methods with their native representations and generators.
VesselTok~\cite{vesseltok2026} is a vessel-specific tokenizer, but decodes fixed-radius centerline point clouds.
3DShape2VecSet~\cite{zhang2023vecset} uses a generic VAE-based architecture but with a continuous neural-field decoder.
We use two datasets for training generative models: VascuSynth~\cite{hamarneh2010vascusynth}, a synthetic procedurally generated tree dataset, and IntrA~\cite{yang2020intra}, a real CoW aneursym dataset.
We illustrate the model pipeline for learning the vessel distribution, and generating new vasculatures in~\cref{fig:gen-pipeline}.

\begin{figure}[t]
\centering
\includegraphics[width=0.92\linewidth]{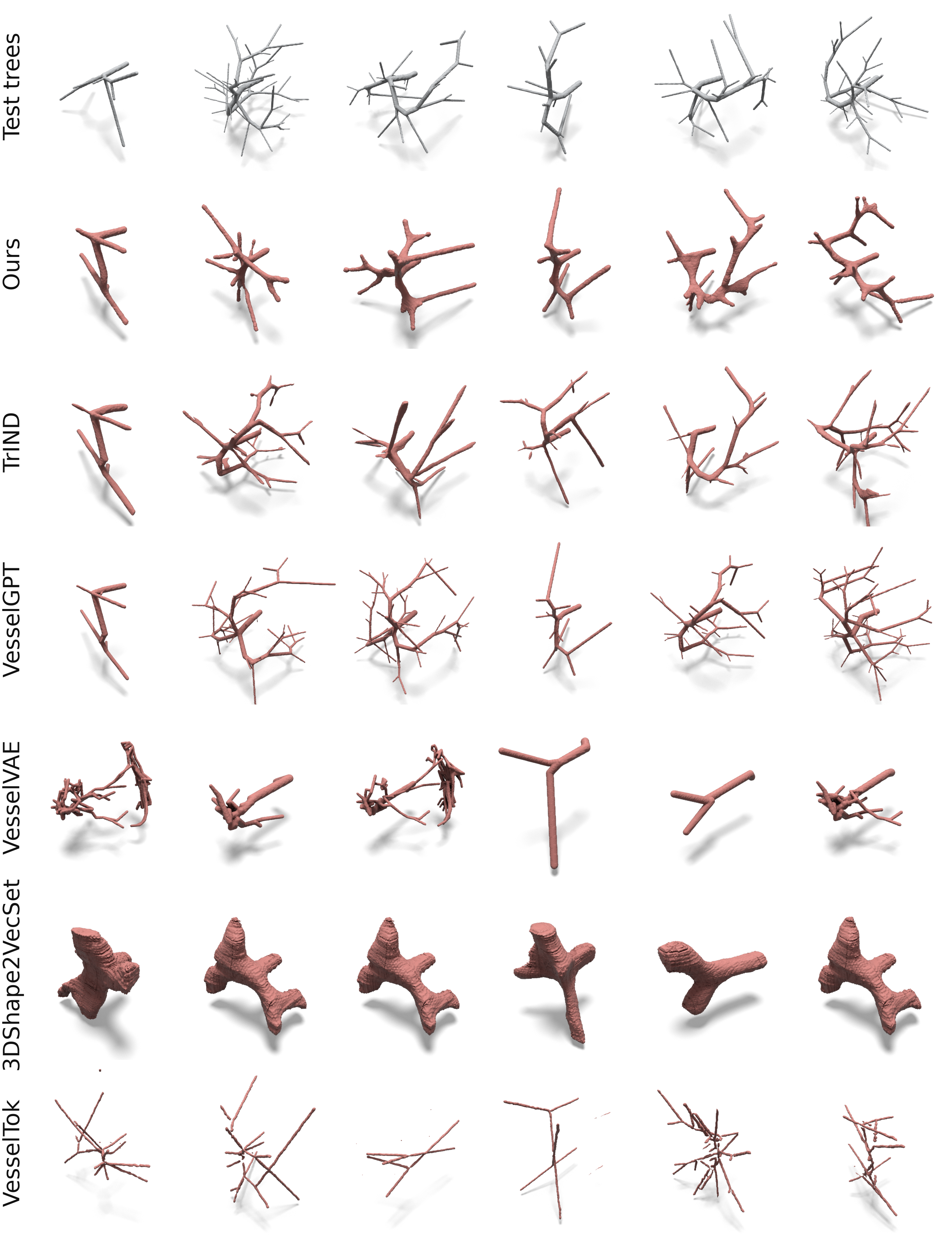}
\caption{\textbf{Unconditional generation on VascuSynth.} The top row shows held-out test trees for reference; subsequent rows show samples from each method.}
\label{fig:vasc}
\end{figure}

\Cref{fig:vasc} shows the failure modes of various generative methods on VascuSynth, such as overly thick surfaces, disconnected branches, and limited variation in tree complexity.
We report the qualitative and quantitative results on both datasets in the main paper (\cref{fig:gen-control,tab:gen}).
\end{document}